\documentclass{article}

\usepackage{microtype}
\usepackage{graphicx}
\usepackage{subcaption}
\usepackage{booktabs} % professional tables
\usepackage{tabularx}
\usepackage{hyperref}

\usepackage[preprint]{icml2027}
\hypersetup{pdfsubject={arXiv preprint}}

\usepackage{amsmath}
\usepackage{amssymb}
\usepackage{mathtools}
\usepackage{amsthm}

\usepackage[capitalize,noabbrev]{cleveref}

\theoremstyle{plain}
\newtheorem{theorem}{Theorem}[section]
\newtheorem{proposition}[theorem]{Proposition}
\newtheorem{lemma}[theorem]{Lemma}
\newtheorem{corollary}[theorem]{Corollary}
\theoremstyle{definition}

\theoremstyle{remark}

\usepackage[textsize=tiny]{todonotes}
\graphicspath{{figs/}}

\makeatletter
\renewcommand{\Notice@String}{\phantom{.}}
\makeatother
\icmltitlerunning{Multi-Evidence Attention for Autonomous Driving Planners}

\begin{document}
\raggedbottom

\twocolumn[
\icmltitle{Multi-Evidence Attention for Autonomous Driving Planners}

\begin{icmlauthorlist}
    \icmlauthor{Lechen Hu}{aff1,aff2}
    \icmlauthor{Zhengxian Chen}{aff2}
    \icmlauthor{Maolin Wang}{aff3}
    \icmlauthor{Yuhang Cheng}{aff4}
    \icmlauthor{Zhirong Liang}{aff1}
    \icmlauthor{Chaosheng Huang}{aff2}
    \icmlauthor{Mingxuan Zhang}{aff1}
    \icmlauthor{Jun Li}{aff2}
\end{icmlauthorlist}

\icmlaffiliation{aff1}{
    Hangzhou International Innovation Institute,
    Beihang University
}

\icmlaffiliation{aff2}{
    School of Vehicle and Mobility,
    Tsinghua University
}

\icmlaffiliation{aff3}{
    City University of Hong Kong
}

\icmlaffiliation{aff4}{
    University of Chinese Academy of Sciences
}

\icmlkeywords{Autonomous Driving, Multi-Evidence Attention,
Trajectory Planning}

\vskip 0.3in
]

\printAffiliationsAndNotice{}

% sec/0_abstract.tex -- abstract
% ICML rule: a single paragraph, ideally 4--6 sentences.

\begin{abstract}
Autonomous driving planning is inherently a multi-evidence 
decision-making problem, where safety depends on the joint 
consideration of multiple traffic factors. The importance of 
these factors, however, is governed by state-dependent safety 
constraints and does not necessarily align with their learned 
attention salience. Through mathematical analysis, we show that 
exponential competition in attention can induce imbalanced 
learning dynamics, leaving substantial residual fitting errors 
in subdominant yet safety-critical evidence. Near safety 
boundaries, such errors can disproportionately affect planning 
outcomes. Motivated by this insight, we introduce Multi-Evidence 
Attention, a simple attention formulation that facilitates the 
learning and utilization of multiple decision-relevant cues. 
We employ normalized sigmoid attention to relax exponential 
competition and reveal its asymmetric learning benefits under 
finite training. We further incorporate weighted covariance 
into attention aggregation, capturing second-order evidence 
structure beyond first-order statistics. Together, these 
designs promote more effective evidence learning and 
representation within driving planners. Experiments demonstrate 
that our approach achieves state-of-the-art planning performance, 
with particularly pronounced improvements in challenging 
scenarios and a substantial reduction in critical planning 
failures. Using only front-view observations, our method 
achieves a PDMS of 90.5 on NAVSIM.
\end{abstract}

% Citation examples (natbib is loaded by icml2027.sty):
%   \citet{langley00} argue that ...          -> Langley (2000) argue that ...
%   ... as shown in prior work \citep{langley00}.
\section{Introduction}

Autonomous driving planning is inherently a multi-constraint
decision-making problem, where safe and feasible trajectories
depend on the joint consideration of diverse traffic factors,
including surrounding vehicles, road structures, and their
dynamic interactions
\citep{werling2010frenet,paden2016survey,schwarting2018planning}.
Recent advances in end-to-end autonomous driving have
established Transformer-based architectures as a powerful
paradigm for scene information integration and trajectory
planning
\citep{chitta2023transfuser,renz2022plant,hu2023uniad,
jiang2023vad,jia2025drivetransformer}.
The development of latent world representations further
facilitates planning directly from visual features
\citep{Li2025LAW,Wang2026DriveJEPA,Lu2026DAWN}.
However, driving planning exhibits a distinctive constraint
structure: the importance of traffic factors varies with
scene states and the activation of their associated safety
constraints. A traffic factor that plays a secondary role
in ordinary scenarios may become critical to trajectory
feasibility near a safety boundary.
Imitation-based driving planners primarily acquire
decision-making capabilities by fitting expert trajectories,
while trajectory fitting accuracy and driving safety are
governed by different mathematical structures
\citep{bansal2019chauffeurnet,dauner2023parting,
dauner2024navsim}.
This raises a fundamental question:
\textit{How does attention competition shape the learning
dynamics of different traffic cues and consequently affect
the safety of driving decisions?}

Through targeted interventions on safety-related features
within driving planners, we observe that enhancing the
contributions of subdominant evidence can improve planning
performance in challenging scenarios, even when such evidence
has already received attention.
This observation highlights the distinction between attention
salience and the sufficiency of evidence learning and
utilization
\citep{jain2019attention,kobayashi2020attention}.
Motivated by this observation, we investigate the competitive
structure of attention normalization from the perspective
of learning dynamics.
The exponential normalization in standard attention
\citep{vaswani2017attention} amplifies relative differences
in feature responses, inducing different error convergence
rates across evidence under finite training.
Our mathematical analysis reveals an asymmetric learning
effect: when dominant evidence has been sufficiently learned,
reallocating part of its attention weight toward
insufficiently learned subdominant evidence can yield
greater net learning benefits and reduce residual fitting
errors along safety-critical directions.
Near safety boundaries, even a modest reduction in such
directional errors can determine whether a planned trajectory
satisfies a safety constraint.
This finding establishes a mathematical connection between
attention competition, evidence learning dynamics, and
safety-constrained decision-making, highlighting the
importance of sufficiently learning multiple pieces of
decision-relevant evidence in autonomous driving.

Motivated by these insights, we introduce
\textbf{Multi-Evidence Attention}, an attention formulation
designed to facilitate multi-evidence learning and
representation within driving planners.
First, we employ normalized sigmoid attention
\citep{chorowski2015attention} to relax exponential
competition while preserving the relative ordering of
feature responses, improving the learning conditions
of subdominant evidence and facilitating the learning
of multiple potentially safety-critical cues.
Furthermore, inspired by higher-order statistical
representation learning
\citep{li2017second,okabe2018attentive,gao2019global},
we incorporate weighted covariance into attention
aggregation, capturing cross-dimensional covariance
among evidence.
These two designs complement one another through
evidence weighting and feature aggregation, improving
the learning and representation of decision-relevant cues.

Our main contributions are summarized as follows:

\begin{itemize}
    \item Starting from the mathematical structure of
    multi-constraint driving decisions, we establish a
    connection between attention competition, asymmetric
    learning benefits under finite training, and residual
    fitting errors along safety-critical directions.
    This insight motivates an attention normalization
    design that facilitates the learning of subdominant
    yet safety-critical evidence.

    \item We introduce a covariance-augmented attention
    aggregation mechanism that captures second-order
    statistical structures among evidence, enhancing the
    multi-evidence representation capability of driving
    planners.

    \item By optimizing attention computations without
    introducing additional functional modules, our approach
    achieves a PDMS of 90.5 on NAVSIM using only front-view
    visual observations, outperforming the baseline and
    multiple advanced driving planners while substantially
    improving planning performance in challenging scenarios.
\end{itemize}

\begin{figure*}[t]
    \centering
    \scalebox{1}[0.90]{%
        \includegraphics[width=0.99\textwidth]{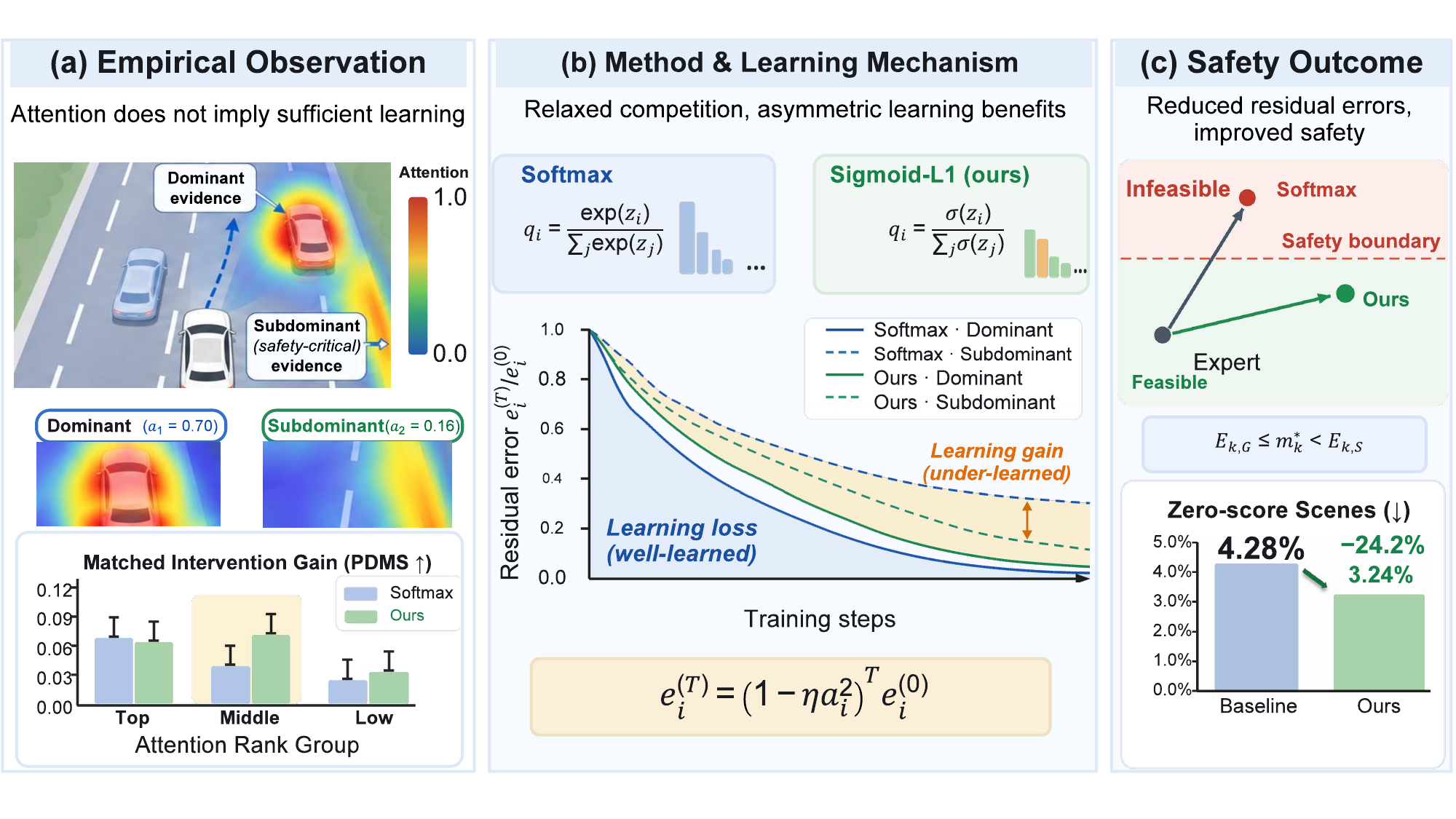}
    }
    \caption{
    Multi-Evidence Attention. (a) Subdominant evidence can
    improve decisions. (b) Relaxed competition redistributes
    attention weights. (c) Lower safety-critical residual
    errors can change constraint satisfaction near boundaries.
    }
    \label{fig:motivation}
\end{figure*}
% sec/2_related.tex -- related work

\section{Related Work}

\subsection{End-to-End Autonomous Driving}

End-to-end autonomous driving integrates scene understanding
and trajectory planning within a unified learning framework.
Early studies learn driving policies through imitation learning
\citep{bansal2019chauffeurnet,chen2019learning}, while subsequent
works employ Transformer architectures to integrate scene
information and model interactions among traffic elements
\citep{chitta2023transfuser,renz2022plant,hu2023uniad,
jiang2023vad,weng2024paradrive,jia2025drivetransformer}.
Recent approaches further enhance planning capabilities through
multimodal trajectory generation, probabilistic planning,
and reinforcement learning
\citep{li2024hydramdp,liao2025diffusiondrive,jiang2026vadv2,
zhou2025autovla,li2026recogdrive,wang2026meanfuser}.
In this work, we focus on the fundamental attention computations
within driving planners to improve their evidence learning
and decision-making capabilities.

\subsection{World Models for Autonomous Driving}

World models enhance driving decisions by learning predictive
representations of scene dynamics.
Latent world models incorporate future scene information
into trajectory planning
\citep{Li2025LAW,Zheng2025World4Drive,Li2025WoTE,
Zhang2025SeerDrive}, while generative approaches explore
the integration of future visual prediction and driving actions
\citep{Zhang2025Epona,Xia2026DriveLaW,liu2026driveva}.
Recent studies further investigate joint world-action modeling
and predictive representation learning for autonomous driving
\citep{Wang2026DriveJEPA,Lu2026DAWN,jia2026driveworldvla,
wang2026wajepa}.
These developments provide informative scene representations
for driving planners, motivating the study of how such
representations are effectively utilized for decision-making.

\subsection{Attention and Feature Aggregation}

Standard attention employs softmax normalization and weighted
feature aggregation
\citep{vaswani2017attention}.
Alternative sigmoid-based formulations have been explored
to moderate attention concentration and improve the properties
of attention computations
\citep{chorowski2015attention,ramapuram2025sigmoid}.
Meanwhile, the contributions of attended features depend on
both attention weights and feature representations
\citep{jain2019attention,kobayashi2020attention}.
Higher-order statistical learning further enhances feature
representations through covariance and attentive statistics
pooling
\citep{li2017second,okabe2018attentive,gao2019global}.
Building upon these insights, we study evidence learning
under attention competition and incorporate second-order
statistics into attention aggregation for safety-critical
driving planning.

% \paragraph{Line of work A.} ...

% \paragraph{Line of work B.} ...

\section{Multi-Evidence Attention}
\label{sec:method}

\subsection{Safety-Constrained Planning}
\label{sec:safety_planning}

Autonomous driving planning can be formulated as a
state-dependent constrained optimization problem
\citep{werling2010frenet,paden2016survey,
schwarting2018planning}.
Given a traffic scene $X$, an ideal driving trajectory
$\tau^*(X)$ is obtained by solving
\begin{equation}
\begin{aligned}
    \tau^*(X) &\in \arg\min_{\tau} J(\tau,X),\\
    \mathrm{s.t.}\quad
    &g_k(\tau,X)\geq 0,\quad k=1,\ldots,K,
\end{aligned}
\label{eq:constrained_planning}
\end{equation}
where $J$ denotes the planning objective and $g_k$
represents the $k$-th safety constraint, such as collision
avoidance or road boundary compliance. The feasible
trajectory space is given by
\begin{equation}
    \mathcal{F}(X)
    =
    \bigcap_{k=1}^{K}
    \{\tau:g_k(\tau,X)\geq 0\}.
\label{eq:feasible_space}
\end{equation}
Trajectory feasibility therefore requires the simultaneous
satisfaction of multiple constraints. Satisfying one
constraint cannot compensate for the violation of another.

Under standard constraint qualifications, a local optimum
satisfies the Karush--Kuhn--Tucker (KKT) conditions
\citep{boyd2004convex}:
\begin{equation}
\begin{aligned}
    \nabla_\tau J(\tau^*,X)
    &=
    \sum_{k=1}^{K}
    \lambda_k^*\nabla_\tau g_k(\tau^*,X),\\
    \lambda_k^*&\geq 0,\\
    \lambda_k^*g_k(\tau^*,X)&=0.
\end{aligned}
\label{eq:kkt}
\end{equation}
Complementary slackness reveals the state-dependent nature
of constraint activity. When $g_k(\tau^*,X)>0$, the
corresponding constraint is inactive and $\lambda_k^*=0$.
At the feasibility boundary, a constraint may influence
the optimal decision through a nonzero multiplier.
Consequently, the active constraint set
\begin{equation}
    \mathcal{A}(X)
    =
    \{k:g_k(\tau^*(X),X)=0\}
\label{eq:active_constraints}
\end{equation}
varies with the traffic scene.
For instance, a road boundary that is inactive during
ordinary driving may become critical during an evasive
maneuver.
A traffic cue with a secondary role in one scene can
therefore become essential to trajectory feasibility
in another.

Imitation-based driving planners learn a planning mapping
by fitting expert demonstrations
\citep{bansal2019chauffeurnet,chen2019learning}:
\begin{equation}
    \min_{\theta}
    \mathbb{E}_{(X,\tau_{\mathrm{exp}})\sim\mathcal{D}}
    \left[
        \ell(f_\theta(X),\tau_{\mathrm{exp}})
    \right],
\label{eq:imitation_objective}
\end{equation}
where $f_\theta$ denotes the learnable planner and
$\tau_{\mathrm{exp}}$ is the expert trajectory.
While trajectory fitting measures the discrepancy between
predicted and demonstrated trajectories, driving safety
depends on the satisfaction of multiple constraints
\citep{dauner2023parting,dauner2024navsim}.
Trajectories with comparable fitting errors can therefore
exhibit substantially different safety outcomes,
particularly near feasibility boundaries.
This motivates us to investigate how attention-based
planners learn multiple traffic cues and how their
residual fitting errors affect safety-critical decisions.

\subsection{Attention Competition and Evidence Learning}
\label{sec:attention_learning}

To understand the effect of attention competition on
safety-constrained planning, we establish three successive
results: (i) attention weights induce different error
convergence rates and asymmetric marginal learning
benefits; (ii) relaxing exponential competition can
reduce residual fitting errors along safety-critical
directions; and (iii) such directional error reductions
can alter constraint satisfaction through the threshold
structure of driving safety.

\paragraph{Attention Competition.}

Given $N$ evidence representations
$\{v_i\}_{i=1}^{N}$ and their corresponding attention
logits $\{z_i\}_{i=1}^{N}$, standard attention
\citep{vaswani2017attention} computes
\begin{equation}
    h=\sum_{i=1}^{N}a_iv_i,
    \qquad
    a_i=
    \frac{\exp(z_i)}
    {\sum_{j=1}^{N}\exp(z_j)}.
\label{eq:standard_attention}
\end{equation}
The relative weights of two evidence representations
satisfy
\begin{equation}
    \frac{a_i}{a_j}=\exp(z_i-z_j).
\label{eq:exponential_competition}
\end{equation}
Thus, differences in attention logits are exponentially
reflected in their relative aggregation weights.
This competition affects not only information aggregation
during forward propagation but also evidence learning
during backpropagation.
Holding the attention weights fixed, the direct gradient
received by the value representation $v_i$ is
\begin{equation}
    \frac{\partial\mathcal{L}}{\partial v_i}
    =
    a_i\frac{\partial\mathcal{L}}{\partial h}.
\label{eq:value_gradient}
\end{equation}
Attention weights therefore regulate both the contribution
of evidence to the current representation and its direct
learning signal.

To characterize the resulting learning dynamics, we
consider a local model of the planning mapping with
scalar feature bases $\{\phi_i(X)\}_{i=1}^{N}$:
\begin{equation}
\begin{aligned}
    \tau^*(X)
    &=\sum_{i=1}^{N}b_i\phi_i(X),\\
    \hat{\tau}(X)
    &=\sum_{i=1}^{N}a_i\theta_i\phi_i(X),
\end{aligned}
\label{eq:local_learning_model}
\end{equation}
where $\tau^*$ is a locally feasible reference mapping,
$b_i$ is its target coefficient, and $\theta_i$ is the
corresponding learnable coefficient.
To isolate the effect of attention weighting, we consider
fixed attention weights and orthonormal feature bases,
i.e.,
$\mathbb{E}_X[\phi_i(X)\phi_j(X)]=\delta_{ij}$.
Under a squared fitting objective, the local learning
problem becomes
\begin{equation}
\begin{aligned}
    \mathcal{L}(\theta)
    &=
    \frac{1}{2}\mathbb{E}_X
    \left[
        \|\hat{\tau}(X)-\tau^*(X)\|_2^2
    \right]\\
    &=
    \frac{1}{2}\sum_{i=1}^{N}
    \|a_i\theta_i-b_i\|_2^2.
\end{aligned}
\label{eq:local_learning_objective}
\end{equation}
We first establish the relationship between attention
weighting and the marginal benefits of evidence learning
under finite training.

\paragraph{Asymmetric Learning Benefits.}

\begin{lemma}[Asymmetric Learning Benefits]
\label{lem:asymmetric_learning}
Consider the local learning model in
Eq.~\eqref{eq:local_learning_objective}, optimized by
gradient descent with learning rate $\eta$ satisfying
$0<\eta a_i^2<1$.
Let $e_i^{(t)}=b_i-a_i\theta_i^{(t)}$ denote the
residual fitting error at training step $t$.
After $T$ training steps,
\begin{equation}
    e_i^{(T)}
    =
    (1-\eta a_i^2)^T e_i^{(0)}.
\label{eq:residual_dynamics}
\end{equation}
For a nonzero initial error, the normalized residual
error and its marginal learning benefit are
\begin{equation}
\begin{aligned}
    D_T(a)
    &=
    \frac{\|e^{(T)}\|_2}{\|e^{(0)}\|_2}
    =
    (1-\eta a^2)^T,\\
    B_T(a)
    &=
    -\frac{\partial D_T(a)}{\partial a}\\
    &=
    2\eta Ta(1-\eta a^2)^{T-1}.
\end{aligned}
\label{eq:marginal_learning_benefit}
\end{equation}
For $T>1$, if the stationary point lies in the admissible
weight interval, $B_T(a)$ attains its maximum at
\begin{equation}
    a^*=\frac{1}{\sqrt{\eta(2T-1)}},
\label{eq:optimal_marginal_weight}
\end{equation}
and decreases for $a>a^*$.
\end{lemma}

The proof is provided in
Appendix~\ref{app:proof_asymmetric_learning}.

Lemma~\ref{lem:asymmetric_learning} shows that attention
weights shape the effective learning rate of evidence
through $a_i^2$.
However, faster error convergence does not imply that
continually increasing an attention weight yields
greater learning benefits.
As illustrated in Figure~\ref{fig:motivation}(b),
well-learned dominant evidence can enter a region of
diminishing marginal benefits, whereas subdominant
evidence may retain substantial learning potential.

Consider transferring a small weight $\epsilon$ from
dominant evidence $i$ to subdominant evidence $j$.
The reduction in their combined normalized residual
errors is
\begin{equation}
\begin{aligned}
    \Delta D
    &=
    D_T(a_i)+D_T(a_j)\\
    &\quad-D_T(a_i-\epsilon)
    -D_T(a_j+\epsilon)\\
    &=
    \epsilon
    \left[B_T(a_j)-B_T(a_i)\right]
    +O(\epsilon^2).
\end{aligned}
\label{eq:asymmetric_redistribution}
\end{equation}
When $B_T(a_j)>B_T(a_i)$, the learning benefit of
the receiving evidence exceeds the learning cost of
the donating evidence for sufficiently small
$\epsilon$.
This asymmetry motivates a redistribution of attention
weights toward evidence with greater remaining
learning potential.

\paragraph{Multi-Evidence Normalization.}

The preceding analysis motivates an attention
normalization that moderates competition while
preserving the relative ordering of evidence.
Changing the exponential base merely rescales attention
logits without altering the exponential competition
structure.
We instead employ normalized sigmoid attention
\citep{chorowski2015attention}:
\begin{equation}
    q_i
    =
    \frac{\sigma(z_i)}
    {\sum_{j=1}^{N}\sigma(z_j)},
    \qquad
    \sigma(z)=\frac{1}{1+\exp(-z)}.
\label{eq:mea_normalization}
\end{equation}
Let $p_i$ denote the corresponding softmax weight.
For identical attention logits, whenever $z_i>z_j$,
\begin{equation}
    1<
    \frac{q_i}{q_j}
    <
    \frac{p_i}{p_j}.
\label{eq:competition_comparison}
\end{equation}
Normalized sigmoid attention thus preserves the relative
ordering of evidence while reducing their relative
weight disparities.

Furthermore, using the identity
$\sigma(z_i)=\exp(z_i)[1-\sigma(z_i)]$, we obtain
\begin{equation}
    \frac{q_i}{p_i}
    =
    \frac{1-\sigma(z_i)}
    {\sum_{j=1}^{N}p_j[1-\sigma(z_j)]}.
\label{eq:weight_redistribution}
\end{equation}
Since $1-\sigma(z_i)$ strictly decreases with $z_i$,
Eq.~\eqref{eq:weight_redistribution} characterizes a
redistribution of attention weights from higher-response
evidence toward lower-response evidence.
Combined with Lemma~\ref{lem:asymmetric_learning},
this redistribution provides improved learning
conditions for subdominant evidence while maintaining
the relative emphasis on dominant evidence.

\paragraph{Safety-Critical Residual Errors.}

In safety-constrained driving, residual fitting errors
associated with different evidence representations
do not contribute equally to trajectory feasibility.
To connect evidence learning with the constraint
structure in Section~\ref{sec:safety_planning}, we
define the residual fitting error along the $k$-th
safety-critical direction as
\begin{equation}
    E_k
    =
    -\nabla_\tau g_k(\tau^*,X)^\top
    (\hat{\tau}-\tau^*).
\label{eq:safety_direction_error}
\end{equation}
A positive $E_k$ represents an error component that
reduces the safety margin to first order.
Substituting Eqs.~\eqref{eq:local_learning_model}
and~\eqref{eq:residual_dynamics} into
Eq.~\eqref{eq:safety_direction_error} gives
\begin{equation}
    E_{k,\mathcal{N}}^{(T)}
    =
    \sum_{i=1}^{N}
    w_{ki,\mathcal{N}}
    D_T(a_i^{\mathcal{N}}),
\label{eq:safety_error_decomposition}
\end{equation}
where $\mathcal{N}$ denotes the normalization method
and
\begin{equation}
    w_{ki,\mathcal{N}}
    =
    \phi_i(X)
    \nabla_\tau g_k(\tau^*,X)^\top
    e_{i,\mathcal{N}}^{(0)}
\label{eq:safety_contribution}
\end{equation}
is the signed contribution of the initial evidence
error along the $k$-th safety direction.

To isolate the effect of weight redistribution, we
compare the two normalizations from a common initial
effective fitting error, yielding
\begin{equation}
    E_{k,S}^{(T)}-E_{k,G}^{(T)}
    =
    \sum_{i=1}^{N}
    w_{ki}
    \left[D_T(p_i)-D_T(q_i)\right],
\label{eq:safety_error_difference}
\end{equation}
where $S$ and $G$ denote softmax and normalized sigmoid,
respectively.
Equation~\eqref{eq:safety_error_difference} unifies
directional safety contributions, attention weighting,
and finite-time error convergence.
Based on this relationship, we establish the following
result.

\begin{proposition}[Safety-Critical Residual Error Reduction]
\label{prop:safety_error_reduction}
Let
$\mathcal{I}_+=\{i:q_i>p_i\}$ and
$\mathcal{I}_-=\{i:q_i<p_i\}$
denote the evidence sets receiving and donating weights,
respectively.
Under the local learning model, fixed common logits,
common initial effective fitting errors, and a learning
rate satisfying the conditions of
Lemma~\ref{lem:asymmetric_learning} for both
normalizations, suppose that $w_{ki}\geq 0$ for all
$i\in\mathcal{I}_+$, with at least one
$j\in\mathcal{I}_+$ satisfying $w_{kj}>0$.
Then there exists a finite training step $T_0$ such that
\begin{equation}
    T>T_0
    \quad\Longrightarrow\quad
    E_{k,G}^{(T)}<E_{k,S}^{(T)}.
\label{eq:safety_error_reduction}
\end{equation}
\end{proposition}

The key to Proposition~\ref{prop:safety_error_reduction}
is the ordered nature of weight redistribution.
Let
$a_H=\min_{i\in\mathcal{I}_-}q_i$ and
$W_H=\sum_{i\in\mathcal{I}_-}|w_{ki}|$.
The directional error improvement satisfies
\begin{equation}
\begin{aligned}
    E_{k,S}^{(T)}-E_{k,G}^{(T)}
    \geq {}&
    w_{kj}
    \left[D_T(p_j)-D_T(q_j)\right]\\
    &-W_HD_T(a_H).
\end{aligned}
\label{eq:safety_error_lower_bound}
\end{equation}
By Eq.~\eqref{eq:weight_redistribution},
$a_H>q_j>p_j$.
Consequently, the upper bound on the learning cost
of the donating evidence decays faster than the
learning benefit of the receiving safety-critical
evidence.
The complete proof is given in
Appendix~\ref{app:proof_safety_error}.

This result demonstrates how asymmetric evidence
learning benefits translate into reduced residual
fitting errors along critical safety directions.
The threshold structure of driving safety further
amplifies the decision value of these directional
improvements.

\begin{corollary}[Safety Boundary Recovery]
\label{cor:safety_boundary}
Let $m_k^*=g_k(\tau^*,X)$ denote the safety margin
of the reference trajectory.
Suppose that $g_k$ has an $L_k$-Lipschitz continuous
gradient in a neighborhood containing the reference
and predicted trajectories.
Define
\begin{equation}
    C_{k,\mathcal{N}}
    =
    \frac{L_k}{2}
    \|\hat{\tau}_{\mathcal{N}}-\tau^*\|_2^2.
\label{eq:safety_remainder_bound}
\end{equation}
If
\begin{equation}
    E_{k,G}^{(T)}+C_{k,G}
    \leq m_k^*
    <
    E_{k,S}^{(T)}-C_{k,S},
\label{eq:safety_threshold}
\end{equation}
then
\begin{equation}
    g_k(\hat{\tau}_G,X)\geq 0,
    \qquad
    g_k(\hat{\tau}_S,X)<0.
\label{eq:safety_constraint_recovery}
\end{equation}
\end{corollary}

\begin{proof}
A local Taylor expansion of the safety constraint yields
\begin{equation}
    g_k(\hat{\tau}_{\mathcal{N}},X)
    =
    m_k^*-E_{k,\mathcal{N}}^{(T)}
    +R_{k,\mathcal{N}},
\label{eq:safety_taylor}
\end{equation}
where $|R_{k,\mathcal{N}}|\leq C_{k,\mathcal{N}}$.
Substituting Eq.~\eqref{eq:safety_threshold} into
Eq.~\eqref{eq:safety_taylor} directly establishes
Eq.~\eqref{eq:safety_constraint_recovery}.
\end{proof}

Corollary~\ref{cor:safety_boundary} reveals the
\emph{safety threshold effect} of directional fitting
errors.
As illustrated in Figure~\ref{fig:motivation}(c),
even trajectories with comparable overall fitting
errors can lie on opposite sides of a safety boundary.
Near such boundaries, a modest reduction in
safety-critical residual errors can restore constraint
satisfaction.
This provides a mathematical explanation for the
pronounced improvements in challenging driving
scenarios obtained by moderating attention competition.

\subsection{Second-Order Evidence Aggregation}
\label{sec:second_order_aggregation}

The preceding analysis addresses the distribution of
attention weights for evidence learning.
We further investigate how multiple evidence
representations are aggregated for driving decisions.
Conventional attention computes the weighted
first-order moment
\begin{equation}
    \mu=\sum_{i=1}^{N}a_iv_i,
    \qquad
    \sum_{i=1}^{N}a_i=1.
\label{eq:first_order_aggregation}
\end{equation}
Although the first-order moment captures the overall
evidence response, different evidence distributions
may share the same weighted mean while exhibiting
different second-order statistical structures.

To characterize the value of higher-order information,
consider a locally twice continuously differentiable
scalar response function $f(v)$.
Expanding $f(v_i)$ around the weighted mean $\mu$ gives
\begin{equation}
\begin{aligned}
    f(v_i)
    ={}&
    f(\mu)
    +\nabla f(\mu)^\top(v_i-\mu)\\
    &+\frac{1}{2}(v_i-\mu)^\top
    H_f(\mu)(v_i-\mu)
    +R_i,
\end{aligned}
\label{eq:second_order_taylor}
\end{equation}
where $H_f(\mu)$ denotes the Hessian of $f$ at
$\mu$ and $R_i$ is the higher-order remainder.
Since $\sum_i a_i(v_i-\mu)=0$, the weighted
nonlinear response satisfies
\begin{equation}
\begin{aligned}
    \sum_{i=1}^{N}a_if(v_i)
    ={}&
    f(\mu)
    +\frac{1}{2}
    \operatorname{Tr}
    \left(H_f(\mu)\Sigma\right)\\
    &+\sum_{i=1}^{N}a_iR_i,
\end{aligned}
\label{eq:nonlinear_aggregation}
\end{equation}
where
\begin{equation}
    \Sigma
    =
    \sum_{i=1}^{N}
    a_i(v_i-\mu)(v_i-\mu)^\top
\label{eq:weighted_covariance}
\end{equation}
is the attention-weighted covariance matrix.
The second-order term in
Eq.~\eqref{eq:nonlinear_aggregation} characterizes
the interaction between the local curvature of
the response function and the statistical structure
of the evidence.
Thus, the weighted mean alone does not generally
determine the weighted nonlinear response.

Moreover, the weighted covariance admits the
equivalent pairwise formulation
\begin{equation}
    \Sigma
    =
    \frac{1}{2}
    \sum_{i=1}^{N}\sum_{j=1}^{N}
    a_ia_j(v_i-v_j)(v_i-v_j)^\top.
\label{eq:pairwise_covariance}
\end{equation}
This formulation reveals that covariance captures
weighted pairwise differences among evidence
representations, complementing the overall response
encoded by the first-order moment.

Motivated by this analysis and higher-order
statistical representation learning
\citep{li2017second,okabe2018attentive,gao2019global},
we incorporate weighted covariance into attention
aggregation:
\begin{equation}
    h_{\mathrm{MEA}}
    =
    \mu+\gamma\mathcal{P}(\Sigma),
\label{eq:mea_aggregation}
\end{equation}
where $\mathcal{P}(\cdot)$ maps second-order
statistics into the attention output space and
$\gamma$ controls their contribution.
The covariance branch is used in one decoder attention
layer, while Sigmoid-L1 normalization is applied in
both the planning encoder and decoder.
The aggregation weights are obtained from
Eq.~\eqref{eq:mea_normalization}.

Together, multi-evidence normalization and second-order
aggregation address two complementary aspects of
attention-based planning: the distribution of evidence
weights for learning and the representation of evidence
structure for decision-making.
\section{Experiments}
\label{sec:experiments}

\subsection{Experimental Setup}
\begin{table*}[t]
    \centering
    \caption{
    Comparison with representative direct planning
    methods on NAVSIM navtest.
    $^\dagger$ denotes our reproduction. MEA submetrics
    are from a representative checkpoint; PDMS is the
    three-seed mean. Bold and underlined values denote
    the best and second-best results, respectively.
    }
    \label{tab:navsim_main}
    \small
    \setlength{\tabcolsep}{5pt}
    \begin{tabularx}{\textwidth}{@{}Xcccccc@{}}
        \toprule
        Method
        & NC $\uparrow$
        & DAC $\uparrow$
        & TTC $\uparrow$
        & Comfort $\uparrow$
        & EP $\uparrow$
        & PDMS $\uparrow$ \\
        \midrule

        TransFuser \citep{chitta2023transfuser}
        & 97.7 & 92.8 & 92.8 & \textbf{100.0} & 79.2
        & 84.0 \\

        LAW \citep{Li2025LAW}
        & 96.4 & 95.4 & 88.7 & \underline{99.9} & 81.7
        & 84.6 \\

        Epona \citep{Zhang2025Epona}
        & 97.9 & 95.1 & 93.8 & \underline{99.9} & 80.4
        & 86.2 \\

        DriveVLA-W0 (Query) \citep{li2026drivevlaw0}
        & 98.7 & 96.2 & 95.5 & \textbf{100.0} & 82.2
        & 88.4 \\

        Drive-JEPA (Direct) \citep{Wang2026DriveJEPA}
        & 98.7 & 96.2 & 95.5 & \textbf{100.0} & 82.9
        & 89.0 \\

        DriveLaW \citep{Xia2026DriveLaW}
        & 99.0 & 97.1 & \underline{96.7} & \textbf{100.0} & 81.3
        & 89.1 \\

        PerceptDrive \citep{liu2026perceptdrive}
        & \textbf{99.2} & \textbf{99.0} & \textbf{98.0} & \textbf{100.0} & 82.9
        & \underline{90.4} \\

        \midrule

        Drive-JEPA$^\dagger$
        & \underline{99.1} & 96.6 & 96.0 & \textbf{100.0} & \underline{83.0}
        & 89.2 \\

        \textbf{MEA (Ours)}
        & \underline{99.1} & \underline{97.7} & 96.4 & \textbf{100.0} & \textbf{84.1}
        & \textbf{90.5} \\

        \bottomrule
    \end{tabularx}
\end{table*}
We evaluate Multi-Evidence Attention (MEA) on NAVSIM
\citep{dauner2024navsim} and the two-stage Navhard
benchmark. We adopt the direct planning architecture
of Drive-JEPA \citep{Wang2026DriveJEPA}, using only
front-view visual observations. The reproduced baseline is trained to convergence,
achieving a PDMS of 89.2. MEA modifies the
internal attention computations of the planning
Transformer while retaining its original trajectory
prediction framework. We report PDMS on NAVSIM
and EPDMS on Navhard.

We adopt a two-stage training strategy.
First, the planner is optimized with normalized
sigmoid attention while keeping the visual backbone
frozen. Subsequently, we introduce a zero-initialized
covariance projection and optimize it while freezing
the original planner, allowing second-order statistics
to complement the learned first-order representations.
Detailed implementation and evaluation protocols
are provided in the appendix.

% =========================================================
% Table 1: NAVSIM Main Results
% =========================================================

% =========================================================
% Table 2: Navhard Main Results
% =========================================================

\begin{table}[!t]
    \centering
    \caption{
    Comparison with representative direct planning
    methods on Navhard.
    The Epona result is reported in \citet{eponax2026}.
    Bold and underlined values denote the best and
    second-best results, respectively.
    }
    \label{tab:navhard_main}
    \small
    \setlength{\tabcolsep}{4pt}
    \begin{tabularx}{\columnwidth}{@{}Xr@{}}
        \toprule
        Method & EPDMS $\uparrow$ \\
        \midrule

        LTF \citep{tian2026simscale}
        & 23.4 \\

        LTF + SimScale \citep{tian2026simscale}
        & 30.3 \\

        DriveLaW \citep{Xia2026DriveLaW}
        & 30.6 \\

        Epona \citep{Zhang2025Epona}
        & 31.6 \\

        \midrule

        Drive-JEPA$^\dagger$
        & \underline{31.7} \\

        \textbf{MEA (Ours)}
        & \textbf{33.5} \\

        \bottomrule
    \end{tabularx}
\end{table}

\subsection{Main Results}

\paragraph{NAVSIM.}
As shown in Table~\ref{tab:navsim_main}, MEA achieves
a PDMS of 90.5 using only front-view observations,
outperforming multiple advanced direct planning
methods without introducing additional functional
modules.

\paragraph{Navhard.}
MEA achieves an EPDMS of 33.5 on Navhard,
an absolute gain of 1.8 EPDMS points over the
reproduced baseline (Table~\ref{tab:navhard_main}).

\begin{figure}[!t]
    \centering
    \includegraphics[width=\columnwidth]{
        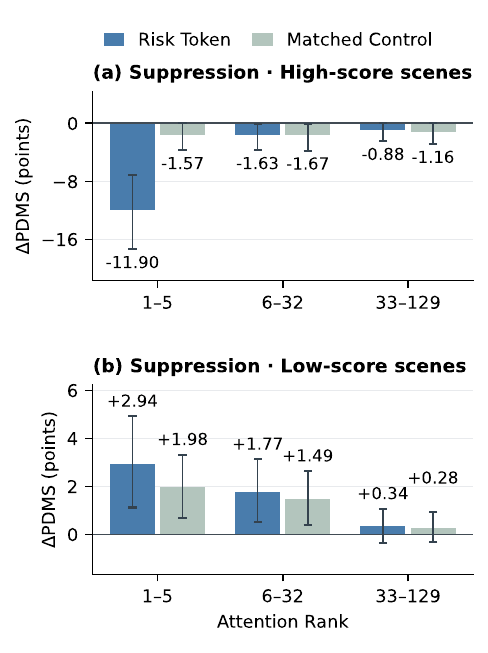}
    \caption{
    Decision relevance across attention ranks.
    Risk-token interventions are compared with
    matched controls in high-scoring and
    low-scoring scenes.
    }
    \label{fig:evidence_relevance}
\end{figure}
% =========================================================
% Table 3: Component Ablation
% =========================================================

\begin{table}[!t]
    \centering
    \caption{Ablation of the proposed components.}
    \label{tab:component_ablation}
    \small
    \setlength{\tabcolsep}{4pt}
    \begin{tabularx}{\columnwidth}{@{}Xcc@{}}
        \toprule
        Configuration
        & PDMS $\uparrow$
        & EPDMS $\uparrow$ \\
        \midrule

        Baseline
        & 89.2 & 31.7 \\

        + Sigmoid-L1
        & 90.3 & 32.7 \\

        + Sigmoid-L1 + Covariance
        & \textbf{90.5} & \textbf{33.5} \\

        \bottomrule
    \end{tabularx}
\end{table}

% =========================================================
% Table 4: Normalization Ablation
% =========================================================

\begin{table}[!t]
    \centering
    \caption{Ablation of normalized-sigmoid power flattening.
    $a_i(L)=\sigma(z_i)^L/\sum_j\sigma(z_j)^L$.}
    \label{tab:normalization_ablation}
    \small
    \setlength{\tabcolsep}{4pt}
    \begin{tabularx}{\columnwidth}{@{}Xr@{}}
        \toprule
        Normalization & PDMS $\uparrow$ \\
        \midrule

        Softmax
        & 89.2 \\

        Sigmoid-L1, $L=0.25$
        & 89.5 \\

        Sigmoid-L1, $L=0.50$
        & 90.2 \\

        Sigmoid-L1, $L=0.75$
        & 90.1 \\

        Sigmoid-L1, $L=1.00$
        & \textbf{90.3} \\

        \bottomrule
    \end{tabularx}
\end{table}

% =========================================================
% Table 5: Attention Location Ablation
% =========================================================

\begin{table}[!t]
    \centering
    \caption{Ablation of Sigmoid-L1 normalization locations
    in the planning Transformer.}
    \label{tab:location_ablation}
    \small
    \begin{tabular*}{\columnwidth}{
        @{\extracolsep{\fill}}ccc@{}}
        \toprule
        Planning Encoder & Planning Decoder & PDMS $\uparrow$ \\
        \midrule

        $\times$ & $\times$
        & 89.2 \\

        $\times$ & $\checkmark$
        & 90.2 \\

        $\checkmark$ & $\checkmark$
        & \textbf{90.3} \\

        \bottomrule
    \end{tabular*}
\end{table}

\subsection{Ablation Studies}

\paragraph{Component Analysis.}
Table~\ref{tab:component_ablation} shows that
multi-evidence normalization improves both benchmarks,
while covariance aggregation further increases PDMS
from 90.3 to 90.5 and EPDMS from 32.7 to 33.5.
Across three random seeds, second-order aggregation
achieves $90.45 \pm 0.01$ PDMS (mean $\pm$ std.),
demonstrating stable performance gains.

\paragraph{Normalization Analysis.}
Sigmoid-L1 improves PDMS from 89.2 to 90.3.
All tested $L<1$ variants underperform $L=1$.

\paragraph{Location Analysis.}
Decoder-only normalization (A3) reaches 90.2 PDMS;
applying it to both encoder and decoder (A4) reaches 90.3.

\subsection{Mechanism Analysis}

% =========================================================
% Figure 2: Evidence Relevance
% =========================================================

\paragraph{Evidence Relevance.}
Risk-token interventions beyond the top-ranked group
also affect planning decisions. In low-scoring scenes,
intervening on ranks 6--32 improves PDMS by 1.8 points,
showing that non-dominant evidence remains decision-relevant
(Figure~\ref{fig:evidence_relevance}).

\begin{table}[!t]
    \centering
    \caption{Linear trajectory probing across initial
    attention ranks after matched training.
    ADE is measured in meters.}
    \label{tab:evidence_learning}
    \small
    \setlength{\tabcolsep}{4pt}
    \begin{tabular*}{\linewidth}{
        @{\extracolsep{\fill}}lccc@{}}
        \toprule
        Rank & Softmax $\downarrow$
        & Sigmoid-L1 $\downarrow$
        & Gain $\uparrow$ \\
        \midrule
        1--5   & 0.839 & \textbf{0.816} & 2.7\% \\
        6--32  & 0.858 & \textbf{0.829} & 3.4\% \\
        33--129 & 0.851 & \textbf{0.808} & \textbf{5.1\%} \\
        \bottomrule
    \end{tabular*}
\end{table}

\paragraph{Evidence Learning.}
Linear probes on last-layer decoder values show ADE
reductions of 2.7\%, 3.4\%, and 5.1\% for high-,
middle-, and low-ranked evidence after matched training.
The larger gains on non-dominant evidence agree with
the asymmetric learning analysis in
Section~\ref{sec:attention_learning}.
% =========================================================
% Figure 3: Scene-Dependent Benefits
% =========================================================

\begin{figure}[!t]
    \centering
    \includegraphics[width=\columnwidth]{
        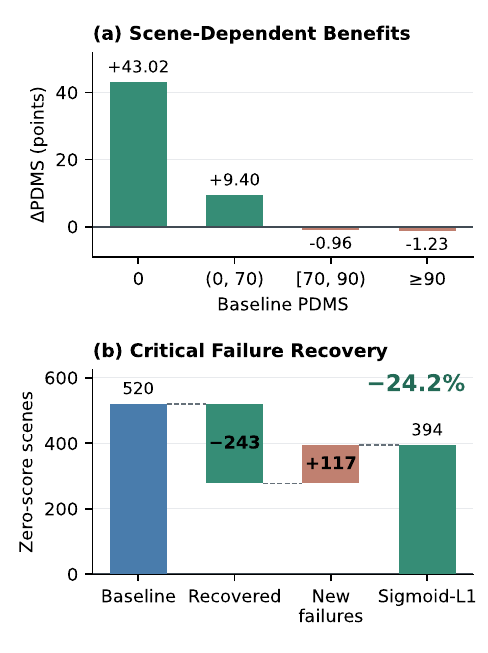}
    \caption{
    Scene-dependent benefits of multi-evidence
    normalization.
    (a) Paired PDMS changes across baseline-defined
    score groups.
    (b) Zero-score transitions over 12,146
    NavTest scenes.
    }
    \label{fig:scene_benefits}
\end{figure}

\paragraph{Scene-Dependent Benefits.}
Compared with Softmax, Sigmoid-L1 improves zero- and
low-score scenes by 43.0 and 9.4 PDMS points, with
small reductions on high-score scenes (Figure~\ref{fig:scene_benefits}).
These groups form 7.2\% of NavTest but contribute
about 2.1 PDMS points overall, outweighing the 1.1-point
loss on the remaining scenes.

\paragraph{Critical Failure Recovery.}
Sigmoid-L1 recovers 243 zero-score scenes and introduces
117 new failures, reducing zero-score cases from 520 to
394 (24.2\%; Figure~\ref{fig:scene_benefits}).
This agrees with the safety-threshold effect in
Corollary~\ref{cor:safety_boundary}.

\section{Conclusion and Limitations}

In this work, we introduced Multi-Evidence Attention (MEA)
for direct driving planners, connecting attention competition
to finite-training evidence learning. Sigmoid-L1 normalization
is applied in both the planning encoder and decoder, while
full covariance aggregation is confined to one decoder
attention layer. MEA achieves 90.5 PDMS on NAVSIM and
33.5 EPDMS on Navhard. Extending the approach to other
sensing configurations and proposal-based planning remains
future work.

% Keep the references after the main text.
\clearpage

%%%%%%%%%%%%%%%%%%%%%%%%%%%%%%% REFERENCES %%%%%%%%%%%%%%%%%%%%%%%%%%%%%%%%%%%%
% Reference style is APA-like; natbib is loaded by icml2027.sty.
\bibliography{refs}

\begin{thebibliography}{43}
\providecommand{\natexlab}[1]{#1}
\providecommand{\url}[1]{\texttt{#1}}
\expandafter\ifx\csname urlstyle\endcsname\relax
  \providecommand{\doi}[1]{doi: #1}\else
  \providecommand{\doi}{doi: \begingroup \urlstyle{rm}\Url}\fi

\bibitem[Bansal et~al.(2019)Bansal, Krizhevsky, and
  Ogale]{bansal2019chauffeurnet}
Bansal, M., Krizhevsky, A., and Ogale, A.
\newblock {ChauffeurNet: Learning to Drive by Imitating the Best and
  Synthesizing the Worst}.
\newblock In \emph{Proceedings of the Robotics: Science and Systems (RSS)},
  Freiburg im Breisgau, Germany, June 2019.
\newblock \doi{10.15607/RSS.2019.XV.031}.

\bibitem[Boyd \& Vandenberghe(2004)Boyd and Vandenberghe]{boyd2004convex}
Boyd, S. and Vandenberghe, L.
\newblock \emph{{Convex Optimization}}.
\newblock Cambridge University Press, Cambridge, 2004.
\newblock ISBN 9780521833783.

\bibitem[Chen et~al.(2020)Chen, Zhou, Koltun, and
  Kr{"a}henb{"u}hl]{chen2019learning}
Chen, D., Zhou, B., Koltun, V., and Kr{"a}henb{"u}hl, P.
\newblock {Learning by Cheating}.
\newblock In \emph{Proceedings of the 3rd Conference on Robot Learning (CoRL)},
  volume 100 of \emph{Proceedings of Machine Learning Research}, pp.\  66--75.
  PMLR, 2020.
\newblock Conference (CoRL 2019) held 30 October--1 November 2019, Osaka,
  Japan; proceedings published 2020.

\bibitem[Chitta et~al.(2023)Chitta, Prakash, Jaeger, Yu, Renz, and
  Geiger]{chitta2023transfuser}
Chitta, K., Prakash, A., Jaeger, B., Yu, Z., Renz, K., and Geiger, A.
\newblock {TransFuser: Imitation with Transformer-Based Sensor Fusion for
  Autonomous Driving}.
\newblock \emph{IEEE Transactions on Pattern Analysis and Machine Intelligence
  (TPAMI)}, 45\penalty0 (11):\penalty0 12878--12895, 2023.
\newblock \doi{10.1109/TPAMI.2022.3200245}.

\bibitem[Chorowski et~al.(2015)Chorowski, Bahdanau, Serdyuk, Cho, and
  Bengio]{chorowski2015attention}
Chorowski, J.~K., Bahdanau, D., Serdyuk, D., Cho, K., and Bengio, Y.
\newblock {Attention-Based Models for Speech Recognition}.
\newblock In \emph{Advances in Neural Information Processing Systems 28 (NIPS
  2015)}, pp.\  577--585, 2015.

\bibitem[Dauner et~al.(2023)Dauner, Hallgarten, Geiger, and
  Chitta]{dauner2023parting}
Dauner, D., Hallgarten, M., Geiger, A., and Chitta, K.
\newblock {Parting with Misconceptions about Learning-based Vehicle Motion
  Planning}.
\newblock In \emph{Proceedings of The 7th Conference on Robot Learning}, volume
  229 of \emph{Proceedings of Machine Learning Research}, pp.\  1268--1281.
  PMLR, 2023.

\bibitem[Dauner et~al.(2024)Dauner, Hallgarten, Li, Weng, Huang, Yang, Li,
  Gilitschenski, Ivanovic, Pavone, Geiger, and Chitta]{dauner2024navsim}
Dauner, D., Hallgarten, M., Li, T., Weng, X., Huang, Z., Yang, Z., Li, H.,
  Gilitschenski, I., Ivanovic, B., Pavone, M., Geiger, A., and Chitta, K.
\newblock {NAVSIM: Data-Driven Non-Reactive Autonomous Vehicle Simulation and
  Benchmarking}.
\newblock In \emph{Advances in Neural Information Processing Systems 37
  (NeurIPS 2024), Datasets and Benchmarks Track}, 2024.

\bibitem[Gao et~al.(2019)Gao, Xie, Wang, and Li]{gao2019global}
Gao, Z., Xie, J., Wang, Q., and Li, P.
\newblock {Global Second-Order Pooling Convolutional Networks}.
\newblock In \emph{Proceedings of the IEEE/CVF Conference on Computer Vision
  and Pattern Recognition (CVPR)}, pp.\  3024--3033, 2019.

\bibitem[{Horizon Robotics World Model Team}(2026)]{eponax2026}
{Horizon Robotics World Model Team}.
\newblock Eponax: Recipes for training and deploying world-action models in the
  real world.
\newblock \emph{arXiv preprint arXiv:2611.35081}, 2026.

\bibitem[Hu et~al.(2023)Hu, Yang, Chen, Li, Sima, Zhu, Chai, Du, Lin, Wang, Lu,
  Jia, Liu, Dai, Qiao, and Li]{hu2023uniad}
Hu, Y., Yang, J., Chen, L., Li, K., Sima, C., Zhu, X., Chai, S., Du, S., Lin,
  T., Wang, W., Lu, L., Jia, X., Liu, Q., Dai, J., Qiao, Y., and Li, H.
\newblock {Planning-Oriented Autonomous Driving}.
\newblock In \emph{Proceedings of the IEEE/CVF Conference on Computer Vision
  and Pattern Recognition (CVPR)}, pp.\  17853--17862, June 2023.

\bibitem[Jain \& Wallace(2019)Jain and Wallace]{jain2019attention}
Jain, S. and Wallace, B.~C.
\newblock {Attention is not Explanation}.
\newblock In \emph{Proceedings of the 2019 Conference of the North American
  Chapter of the Association for Computational Linguistics: Human Language
  Technologies, Volume 1 (Long and Short Papers)}, pp.\  3543--3556,
  Minneapolis, Minnesota, 2019. Association for Computational Linguistics.
\newblock \doi{10.18653/v1/N19-1357}.

\bibitem[Jia et~al.(2026)Jia, Liu, Song, Jia, Ye, Hao, and
  Chen]{jia2026driveworldvla}
Jia, F., Liu, L., Song, Z., Jia, C., Ye, H., Hao, X., and Chen, L.
\newblock {DriveWorld-VLA: Unified Latent-Space World Modeling with
  Vision--Language--Action for Autonomous Driving}.
\newblock In \emph{Proceedings of the 43rd International Conference on Machine
  Learning}, volume 306 of \emph{Proceedings of Machine Learning Research},
  pp.\  51836--51856, 2026.

\bibitem[Jia et~al.(2025)Jia, You, Zhang, and Yan]{jia2025drivetransformer}
Jia, X., You, J., Zhang, Z., and Yan, J.
\newblock {DriveTransformer: Unified Transformer for Scalable End-to-End
  Autonomous Driving}.
\newblock In \emph{International Conference on Learning Representations
  (ICLR)}, 2025.

\bibitem[Jiang et~al.(2023)Jiang, Chen, Xu, Liao, Chen, Zhou, Zhang, Liu,
  Huang, and Wang]{jiang2023vad}
Jiang, B., Chen, S., Xu, Q., Liao, B., Chen, J., Zhou, H., Zhang, Q., Liu, W.,
  Huang, C., and Wang, X.
\newblock {VAD: Vectorized Scene Representation for Efficient Autonomous
  Driving}.
\newblock In \emph{Proceedings of the IEEE/CVF International Conference on
  Computer Vision (ICCV)}, pp.\  8340--8350, October 2023.

\bibitem[Jiang et~al.(2026)Jiang, Chen, Gao, Liao, Zhang, Liu, and
  Wang]{jiang2026vadv2}
Jiang, B., Chen, S., Gao, H., Liao, B., Zhang, Q., Liu, W., and Wang, X.
\newblock {VADv2: End-to-End Vectorized Autonomous Driving via Probabilistic
  Planning}.
\newblock In \emph{International Conference on Learning Representations
  (ICLR)}, 2026.

\bibitem[Kobayashi et~al.(2020)Kobayashi, Kuribayashi, Yokoi, and
  Inui]{kobayashi2020attention}
Kobayashi, G., Kuribayashi, T., Yokoi, S., and Inui, K.
\newblock {Attention is Not Only a Weight: Analyzing Transformers with Vector
  Norms}.
\newblock In \emph{Proceedings of the 2020 Conference on Empirical Methods in
  Natural Language Processing (EMNLP)}, pp.\  7057--7075, Online, 2020.
  Association for Computational Linguistics.
\newblock \doi{10.18653/v1/2020.emnlp-main.574}.

\bibitem[Li et~al.(2017)Li, Xie, Wang, and Zuo]{li2017second}
Li, P., Xie, J., Wang, Q., and Zuo, W.
\newblock {Is Second-Order Information Helpful for Large-Scale Visual
  Recognition?}
\newblock In \emph{Proceedings of the IEEE International Conference on Computer
  Vision (ICCV)}, pp.\  2070--2078, 2017.

\bibitem[Li et~al.(2025{\natexlab{a}})Li, Fan, He, Wang, Chen, Zhang, and
  Tan]{Li2025LAW}
Li, Y., Fan, L., He, J., Wang, Y., Chen, Y., Zhang, Z., and Tan, T.
\newblock {Enhancing End-to-End Autonomous Driving with Latent World Model}.
\newblock In \emph{The Thirteenth International Conference on Learning
  Representations (ICLR 2025)}, 2025{\natexlab{a}}.

\bibitem[Li et~al.(2025{\natexlab{b}})Li, Wang, Liu, He, Fan, and
  Zhang]{Li2025WoTE}
Li, Y., Wang, Y., Liu, Y., He, J., Fan, L., and Zhang, Z.
\newblock {End-to-End Driving with Online Trajectory Evaluation via BEV World
  Model}.
\newblock In \emph{Proceedings of the IEEE/CVF International Conference on
  Computer Vision (ICCV)}, pp.\  27137--27146, October 2025{\natexlab{b}}.

\bibitem[Li et~al.(2026{\natexlab{a}})Li, Shang, Liu, Zhan, Wang, Wang, Chen,
  Wang, An, Tang, Hou, Fan, and Zhang]{li2026drivevlaw0}
Li, Y., Shang, S., Liu, W., Zhan, B., Wang, H., Wang, Y., Chen, Y., Wang, X.,
  An, Y., Tang, C., Hou, L., Fan, L., and Zhang, Z.
\newblock {DriveVLA-W0: World Models Amplify Data Scaling Law in Autonomous
  Driving}.
\newblock In \emph{The Fourteenth International Conference on Learning
  Representations (ICLR 2026)}, 2026{\natexlab{a}}.

\bibitem[Li et~al.(2026{\natexlab{b}})Li, Xiong, Guo, Li, Yan, Xu, Zhou, Chen,
  Sun, Wang, Ma, Chen, Ye, Liu, and Wang]{li2026recogdrive}
Li, Y., Xiong, K., Guo, X., Li, F., Yan, S., Xu, G., Zhou, L., Chen, L., Sun,
  H., Wang, B., Ma, K., Chen, G., Ye, H., Liu, W., and Wang, X.
\newblock {ReCogDrive: A Reinforced Cognitive Framework for End-to-End
  Autonomous Driving}.
\newblock In \emph{The Fourteenth International Conference on Learning
  Representations (ICLR 2026)}, 2026{\natexlab{b}}.

\bibitem[Li et~al.(2024)Li, Li, Wang, Lan, Yu, Ji, Li, Zhu, Kautz, Wu, Jiang,
  and Alvarez]{li2024hydramdp}
Li, Z., Li, K., Wang, S., Lan, S., Yu, Z., Ji, Y., Li, Z., Zhu, Z., Kautz, J.,
  Wu, Z., Jiang, Y.-G., and Alvarez, J.~M.
\newblock {Hydra-MDP: End-to-end Multimodal Planning with Multi-target
  Hydra-Distillation}.
\newblock \emph{arXiv preprint arXiv:2406.06978}, 2024.

\bibitem[Liao et~al.(2025)Liao, Chen, Yin, Jiang, Wang, Yan, Zhang, Li, Zhang,
  Zhang, and Wang]{liao2025diffusiondrive}
Liao, B., Chen, S., Yin, H., Jiang, B., Wang, C., Yan, S., Zhang, X., Li, X.,
  Zhang, Y., Zhang, Q., and Wang, X.
\newblock {DiffusionDrive: Truncated Diffusion Model for End-to-End Autonomous
  Driving}.
\newblock In \emph{Proceedings of the IEEE/CVF Conference on Computer Vision
  and Pattern Recognition (CVPR)}, pp.\  12037--12047, June 2025.

\bibitem[Liu et~al.(2026{\natexlab{a}})Liu, Zhang, Liu, Cui, Xie, Chen, Ye,
  Yang, Nex, and Cheng]{liu2026driveva}
Liu, M., Zhang, D., Liu, J., Cui, J., Xie, H., Chen, G., Ye, H., Yang, M.~Y.,
  Nex, F., and Cheng, H.
\newblock {{DriveVA}: Video Action Models are Zero-Shot Drivers}.
\newblock In \emph{Proceedings of the European Conference on Computer Vision
  (ECCV) 2026}, pp.\  315--335, 2026{\natexlab{a}}.
\newblock \doi{10.1007/978-3-032-37718-0_19}.

\bibitem[Liu et~al.(2026{\natexlab{b}})Liu, Lv, Wang, Fan, Zhao, Zheng, Zhong,
  Xie, Zhao, Liao, Luo, Cai, Zhang, and Ding]{liu2026perceptdrive}
Liu, Y., Lv, T., Wang, B., Fan, H., Zhao, C., Zheng, H., Zhong, X., Xie, Y.,
  Zhao, C., Liao, Z., Luo, L., Cai, Y., Zhang, X.-P., and Ding, W.
\newblock Perceptdrive: Perception prior world-action modeling with adaptive
  expert routing for end-to-end autonomous driving.
\newblock \emph{arXiv preprint arXiv:2607.20175}, 2026{\natexlab{b}}.

\bibitem[Lu et~al.(2026)Lu, Yao, He, Wang, Gu, Li, Liao, He, and
  Peng]{Lu2026DAWN}
Lu, H., Yao, L., He, C., Wang, H., Gu, X., Li, X., Liao, W., He, T., and Peng,
  P.
\newblock {The DAWN of World-Action Interactive Models}.
\newblock \emph{arXiv preprint arXiv:2605.11550}, 2026.

\bibitem[Okabe et~al.(2018)Okabe, Koshinaka, and Shinoda]{okabe2018attentive}
Okabe, K., Koshinaka, T., and Shinoda, K.
\newblock {Attentive Statistics Pooling for Deep Speaker Embedding}.
\newblock In \emph{Proc. Interspeech 2018}, pp.\  2252--2256, 2018.
\newblock \doi{10.21437/Interspeech.2018-993}.

\bibitem[Paden et~al.(2016)Paden, \v{C}\'ap, Yong, Yershov, and
  Frazzoli]{paden2016survey}
Paden, B., \v{C}\'ap, M., Yong, S.~Z., Yershov, D., and Frazzoli, E.
\newblock {A Survey of Motion Planning and Control Techniques for Self-Driving
  Urban Vehicles}.
\newblock \emph{IEEE Transactions on Intelligent Vehicles}, 1\penalty0
  (1):\penalty0 33--55, 2016.
\newblock \doi{10.1109/TIV.2016.2578706}.

\bibitem[Ramapuram et~al.(2025)Ramapuram, Danieli, Dhekane, Weers, Busbridge,
  Ablin, Likhomanenko, Digani, Gu, Shidani, and Webb]{ramapuram2025sigmoid}
Ramapuram, J., Danieli, F., Dhekane, E.~G., Weers, F., Busbridge, D., Ablin,
  P., Likhomanenko, T., Digani, J., Gu, Z., Shidani, A., and Webb, R.
\newblock {Theory, Analysis, and Best Practices for Sigmoid Self-Attention}.
\newblock In \emph{International Conference on Learning Representations (ICLR)
  2025}, 2025.

\bibitem[Renz et~al.(2023)Renz, Chitta, Mercea, Koepke, Akata, and
  Geiger]{renz2022plant}
Renz, K., Chitta, K., Mercea, O.-B., Koepke, A.~S., Akata, Z., and Geiger, A.
\newblock {PlanT: Explainable Planning Transformers via Object-Level
  Representations}.
\newblock In \emph{Proceedings of The 6th Conference on Robot Learning (CoRL
  2022)}, volume 205 of \emph{Proceedings of Machine Learning Research}, pp.\
  459--470. PMLR, 2023.
\newblock Conference held 14--18 December 2022, Auckland, New Zealand;
  proceedings published 2023.

\bibitem[Schwarting et~al.(2018)Schwarting, Alonso-Mora, and
  Rus]{schwarting2018planning}
Schwarting, W., Alonso-Mora, J., and Rus, D.
\newblock {Planning and Decision-Making for Autonomous Vehicles}.
\newblock \emph{Annual Review of Control, Robotics, and Autonomous Systems},
  1\penalty0 (1):\penalty0 187--210, 2018.
\newblock \doi{10.1146/annurev-control-060117-105157}.

\bibitem[Tian et~al.(2026)Tian, Li, Liu, Yang, Qiu, Li, Wang, Gao, Zhang, Wang,
  Ye, Chen, and Li]{tian2026simscale}
Tian, H., Li, T., Liu, H., Yang, J., Qiu, Y., Li, G., Wang, J., Gao, Y., Zhang,
  Z., Wang, L., Ye, H., Chen, L., and Li, H.
\newblock Simscale: Learning to drive via real-world simulation at scale.
\newblock In \emph{Proceedings of the IEEE/CVF Conference on Computer Vision
  and Pattern Recognition}, pp.\  36365--36374, 2026.

\bibitem[Vaswani et~al.(2017)Vaswani, Shazeer, Parmar, Uszkoreit, Jones, Gomez,
  Kaiser, and Polosukhin]{vaswani2017attention}
Vaswani, A., Shazeer, N., Parmar, N., Uszkoreit, J., Jones, L., Gomez, A.~N.,
  Kaiser, {\L}., and Polosukhin, I.
\newblock {Attention is All you Need}.
\newblock In \emph{Advances in Neural Information Processing Systems 30 (NIPS
  2017)}, pp.\  5998--6008, 2017.

\bibitem[Wang et~al.(2026{\natexlab{a}})Wang, Zheng, Liu, Xing, Li, Ma, Ye,
  Chen, Li, Chen, Xia, and Zhang]{wang2026meanfuser}
Wang, J., Zheng, Y., Liu, X., Xing, Z., Li, P., Ma, K., Ye, H., Chen, G., Li,
  G., Chen, L., Xia, Z., and Zhang, Q.
\newblock {MeanFuser: Fast One-Step Multi-Modal Trajectory Generation and
  Adaptive Reconstruction via MeanFlow for End-to-End Autonomous Driving}.
\newblock In \emph{Proceedings of the IEEE/CVF Conference on Computer Vision
  and Pattern Recognition (CVPR)}, pp.\  17884--17893, June 2026{\natexlab{a}}.

\bibitem[Wang et~al.(2026{\natexlab{b}})Wang, Yang, Bai, Zhang, Liu, Zheng,
  Long, Lu, and Lu]{Wang2026DriveJEPA}
Wang, L., Yang, Z., Bai, C., Zhang, G., Liu, X., Zheng, X., Long, X.-X., Lu,
  C.-T., and Lu, C.
\newblock {Drive-JEPA: Video JEPA Meets Multimodal Trajectory Distillation for
  End-to-End Driving}.
\newblock \emph{arXiv preprint arXiv:2601.22032}, 2026{\natexlab{b}}.

\bibitem[Wang et~al.(2026{\natexlab{c}})Wang, Xiang, Zhou, Wang, Huang, Huang,
  Wei, Zhou, Wang, Chen, Xu, Tan, Zhou, and Yang]{wang2026wajepa}
Wang, X., Xiang, Y., Zhou, Y., Wang, J., Huang, M., Huang, J., Wei, D., Zhou,
  T., Wang, X., Chen, G., Xu, Z., Tan, F., Zhou, H., and Yang, M.
\newblock {WA-JEPA: Rethinking the Video JEPA Paradigm for World-Action
  Modeling in Autonomous Driving}.
\newblock \emph{arXiv preprint arXiv:2608.20974}, 2026{\natexlab{c}}.

\bibitem[Weng et~al.(2024)Weng, Ivanovic, Wang, Wang, and
  Pavone]{weng2024paradrive}
Weng, X., Ivanovic, B., Wang, Y., Wang, Y., and Pavone, M.
\newblock {PARA-Drive: Parallelized Architecture for Real-time Autonomous
  Driving}.
\newblock In \emph{Proceedings of the IEEE/CVF Conference on Computer Vision
  and Pattern Recognition (CVPR)}, pp.\  15449--15458, June 2024.

\bibitem[Werling et~al.(2010)Werling, Ziegler, Kammel, and
  Thrun]{werling2010frenet}
Werling, M., Ziegler, J., Kammel, S., and Thrun, S.
\newblock {Optimal Trajectory Generation for Dynamic Street Scenarios in a
  Fren\'et Frame}.
\newblock In \emph{2010 IEEE International Conference on Robotics and
  Automation (ICRA)}, pp.\  987--993, Anchorage, AK, USA, 2010.
\newblock \doi{10.1109/ROBOT.2010.5509799}.

\bibitem[Xia et~al.(2026)Xia, Li, Zhou, Yao, Xiong, Sun, Wang, Ma, Chen, Ye,
  Liu, and Wang]{Xia2026DriveLaW}
Xia, T., Li, Y., Zhou, L., Yao, J., Xiong, K., Sun, H., Wang, B., Ma, K., Chen,
  G., Ye, H., Liu, W., and Wang, X.
\newblock {DriveLaW: Unifying Planning and Video Generation in a Latent Driving
  World}.
\newblock In \emph{Proceedings of the IEEE/CVF Conference on Computer Vision
  and Pattern Recognition (CVPR)}, pp.\  39701--39712, June 2026.

\bibitem[Zhang et~al.(2025{\natexlab{a}})Zhang, Song, Li, Zhu, Deng, and
  Zhang]{Zhang2025SeerDrive}
Zhang, B., Song, N., Li, J., Zhu, X., Deng, J., and Zhang, L.
\newblock {Future-Aware End-to-End Driving: Bidirectional Modeling of
  Trajectory Planning and Scene Evolution}.
\newblock In \emph{Advances in Neural Information Processing Systems 38 Main
  Conference (NeurIPS 2025)}, 2025{\natexlab{a}}.
\newblock \doi{10.52202/085713-0345}.

\bibitem[Zhang et~al.(2025{\natexlab{b}})Zhang, Tang, Hu, Pan, Guo, Liu, Huang,
  Yuan, Zhang, Long, Cao, and Yin]{Zhang2025Epona}
Zhang, K., Tang, Z., Hu, X., Pan, X., Guo, X., Liu, Y., Huang, J., Yuan, L.,
  Zhang, Q., Long, X.-X., Cao, X., and Yin, W.
\newblock {Epona: Autoregressive Diffusion World Model for Autonomous Driving}.
\newblock In \emph{Proceedings of the IEEE/CVF International Conference on
  Computer Vision (ICCV)}, pp.\  27220--27230, October 2025{\natexlab{b}}.

\bibitem[Zheng et~al.(2025)Zheng, Yang, Xing, Zhang, Zheng, Gao, Li, Zhang,
  Xia, Jia, Lang, and Zhao]{Zheng2025World4Drive}
Zheng, Y., Yang, P., Xing, Z., Zhang, Q., Zheng, Y., Gao, Y., Li, P., Zhang,
  T., Xia, Z., Jia, P., Lang, X., and Zhao, D.
\newblock {World4Drive: End-to-End Autonomous Driving via Intention-aware
  Physical Latent World Model}.
\newblock In \emph{Proceedings of the IEEE/CVF International Conference on
  Computer Vision (ICCV)}, pp.\  28632--28642, October 2025.

\bibitem[Zhou et~al.(2025)Zhou, Cai, Zhao, Zhang, Huang, Zhou, and
  Ma]{zhou2025autovla}
Zhou, Z., Cai, T., Zhao, S.~Z., Zhang, Y., Huang, Z., Zhou, B., and Ma, J.
\newblock {AutoVLA: A Vision-Language-Action Model for End-to-End Autonomous
  Driving with Adaptive Reasoning and Reinforcement Fine-Tuning}.
\newblock In \emph{Advances in Neural Information Processing Systems 38
  (NeurIPS 2025)}, 2025.

\end{thebibliography}
\bibliographystyle{icml2027}

%%%%%%%%%%%%%%%%%%%%%%%%%%%%%%% APPENDIX %%%%%%%%%%%%%%%%%%%%%%%%%%%%%%%%%%%%%%%
% The appendix must be part of the SAME PDF: reviewers do not look for a
% separate file. Keep \onecolumn for a one-column appendix, or drop it for a
% two-column appendix. Nothing else about the style may change.
\newpage
\appendix
\onecolumn
% sec/A_appendix.tex -- appendix
% Included after \appendix and \onecolumn in main.tex, so sections here are
% lettered (A, B, ...) and are NOT counted toward the 8-page main-body limit.
% The appendix must live in the same PDF as the main body.

\section{Supplementary Mathematical Analysis}
\label{app:mathematical_proofs}

\subsection{Proof of Asymmetric Learning Benefits}
\label{app:proof_asymmetric_learning}

We provide the complete proof of
Lemma~\ref{lem:asymmetric_learning}.
Recall the local planning model introduced in
Section~\ref{sec:attention_learning}:
\begin{equation}
\begin{aligned}
    \tau^*(X)
    &=\sum_{i=1}^{N}b_i\phi_i(X),\\
    \hat{\tau}(X)
    &=\sum_{i=1}^{N}a_i\theta_i\phi_i(X),
\end{aligned}
\end{equation}
where $b_i,\theta_i\in\mathbb{R}^{d_\tau}$,
$\phi_i(X)\in\mathbb{R}$, and $a_i>0$.
The attention weights are fixed throughout the
local optimization process.

\paragraph{Decomposition of the fitting objective.}
Under the orthonormality condition
\begin{equation}
    \mathbb{E}_X[\phi_i(X)\phi_j(X)]
    =\delta_{ij},
\end{equation}
the expected squared fitting loss satisfies
\begin{align}
    \mathcal{L}(\theta)
    &=
    \frac{1}{2}
    \mathbb{E}_X
    \left[
        \|\hat{\tau}(X)-\tau^*(X)\|_2^2
    \right]
    \notag\\
    &=
    \frac{1}{2}
    \mathbb{E}_X
    \left[
        \left\|
        \sum_{i=1}^{N}
        (a_i\theta_i-b_i)\phi_i(X)
        \right\|_2^2
    \right]
    \notag\\
    &=
    \frac{1}{2}
    \sum_{i=1}^{N}
    \sum_{j=1}^{N}
    (a_i\theta_i-b_i)^\top
    (a_j\theta_j-b_j)
    \mathbb{E}_X[\phi_i(X)\phi_j(X)]
    \notag\\
    &=
    \frac{1}{2}
    \sum_{i=1}^{N}
    \|a_i\theta_i-b_i\|_2^2.
\label{eq:app_loss_decomposition}
\end{align}

\paragraph{Residual error dynamics.}
Define the residual fitting error of evidence $i$
at optimization step $t$ as
\begin{equation}
    e_i^{(t)}
    =
    b_i-a_i\theta_i^{(t)}.
\end{equation}
Differentiating
Eq.~\eqref{eq:app_loss_decomposition}
with respect to $\theta_i$ gives
\begin{equation}
\begin{aligned}
    \nabla_{\theta_i}\mathcal{L}
    &=
    a_i(a_i\theta_i-b_i)\\
    &=-a_ie_i.
\end{aligned}
\end{equation}
Gradient descent with learning rate $\eta$
therefore yields
\begin{equation}
    \theta_i^{(t+1)}
    =
    \theta_i^{(t)}
    +\eta a_ie_i^{(t)}.
\end{equation}
Substituting this update into the residual
definition, we obtain
\begin{align}
    e_i^{(t+1)}
    &=
    b_i-a_i\theta_i^{(t+1)}
    \notag\\
    &=
    b_i-a_i
    \left(
        \theta_i^{(t)}+\eta a_ie_i^{(t)}
    \right)
    \notag\\
    &=
    e_i^{(t)}-\eta a_i^2e_i^{(t)}
    \notag\\
    &=
    (1-\eta a_i^2)e_i^{(t)}.
\label{eq:app_residual_update}
\end{align}
By induction, after $T$ optimization steps,
\begin{equation}
    e_i^{(T)}
    =
    (1-\eta a_i^2)^T e_i^{(0)}.
\label{eq:app_residual_closed_form}
\end{equation}

Under the non-oscillatory convergence condition
\begin{equation}
    0<\eta a_i^2<1,
\end{equation}
the residual attenuation factor is
\begin{equation}
    D_T(a_i)
    =
    (1-\eta a_i^2)^T.
\end{equation}
For a nonzero initial residual, this factor
corresponds to the normalized residual error:
\begin{equation}
    \frac{\|e_i^{(T)}\|_2}
         {\|e_i^{(0)}\|_2}
    =
    D_T(a_i).
\end{equation}
The factor $a_i^2$ determines the effective
convergence rate associated with evidence $i$.

\paragraph{Marginal learning benefits.}
For $T\geq 1$, differentiating the residual
attenuation factor with respect to the attention
weight gives
\begin{equation}
    D_T'(a)
    =
    -2\eta Ta(1-\eta a^2)^{T-1}.
\end{equation}
We define the marginal learning benefit as
\begin{equation}
    B_T(a)
    =
    -D_T'(a)
    =
    2\eta Ta(1-\eta a^2)^{T-1}.
\end{equation}
Since $\eta>0$, $a>0$, and
$1-\eta a^2>0$, it follows that
\begin{equation}
    B_T(a)>0.
\end{equation}
Thus, increasing an evidence weight reduces
its normalized residual error.

However, the magnitude of this improvement
depends nonlinearly on the current weight.
Differentiating $B_T(a)$ once more gives
\begin{align}
    B_T'(a)
    &=
    2\eta T(1-\eta a^2)^{T-1}
    \notag\\
    &\quad
    -4\eta^2T(T-1)a^2
    (1-\eta a^2)^{T-2}
    \notag\\
    &=
    2\eta T(1-\eta a^2)^{T-2}
    \left[
        1-\eta(2T-1)a^2
    \right].
\label{eq:app_marginal_derivative}
\end{align}
For $T>1$, the stationary point is obtained
by solving
\begin{equation}
    1-\eta(2T-1)a^2=0,
\end{equation}
which yields
\begin{equation}
    a^*
    =
    \frac{1}{\sqrt{\eta(2T-1)}}.
\end{equation}
Within the admissible weight interval,
Eq.~\eqref{eq:app_marginal_derivative} implies
\begin{equation}
\begin{cases}
    B_T'(a)>0, & a<a^*,\\
    B_T'(a)=0, & a=a^*,\\
    B_T'(a)<0, & a>a^*.
\end{cases}
\end{equation}
Therefore, if $a^*$ lies in the interior of
the admissible interval, $B_T(a)$ attains
its maximum at $a^*$.

The marginal benefit increases before $a^*$
and decreases after $a^*$.
This establishes the asymmetric marginal learning
benefit under finite optimization.
\hfill$\square$

\paragraph{Weight redistribution.}
Consider two evidence representations $i$ and $j$.
We transfer a small positive weight
$\epsilon$ from evidence $i$ to evidence $j$:
\begin{equation}
    a_i'=a_i-\epsilon,
    \qquad
    a_j'=a_j+\epsilon,
\end{equation}
where $\epsilon$ is chosen such that both updated
weights remain in the admissible interval.

The total attention weight remains unchanged:
\begin{equation}
    a_i'+a_j'=a_i+a_j.
\end{equation}
The reduction in their combined normalized
residual errors is
\begin{equation}
\begin{aligned}
    \Delta D
    ={}&
    D_T(a_i)+D_T(a_j)\\
    &-D_T(a_i-\epsilon)
    -D_T(a_j+\epsilon).
\end{aligned}
\end{equation}
Using Taylor expansion,
\begin{align}
    D_T(a_i-\epsilon)
    &=
    D_T(a_i)-\epsilon D_T'(a_i)
    +O(\epsilon^2),\\
    D_T(a_j+\epsilon)
    &=
    D_T(a_j)+\epsilon D_T'(a_j)
    +O(\epsilon^2).
\end{align}
Consequently,
\begin{align}
    \Delta D
    &=
    \epsilon
    \left[
        D_T'(a_i)-D_T'(a_j)
    \right]
    +O(\epsilon^2)
    \notag\\
    &=
    \epsilon
    \left[
        B_T(a_j)-B_T(a_i)
    \right]
    +O(\epsilon^2).
\label{eq:app_weight_transfer}
\end{align}
If $B_T(a_j)>B_T(a_i)$,
then $\Delta D>0$ for sufficiently small
positive $\epsilon$.
Therefore, redistributing weights toward evidence
with greater marginal learning benefits reduces
their combined normalized residual errors.

\subsection{Properties of Multi-Evidence Normalization}
\label{app:normalization_properties}

Given attention logits $z_1,\ldots,z_N$,
the softmax and normalized sigmoid weights
are defined as
\begin{equation}
    p_i
    =
    \frac{\exp(z_i)}
    {\sum_{j=1}^{N}\exp(z_j)},
\end{equation}
and
\begin{equation}
    q_i
    =
    \frac{\sigma(z_i)}
    {\sum_{j=1}^{N}\sigma(z_j)},
    \qquad
    \sigma(z)=\frac{1}{1+\exp(-z)}.
\end{equation}

Both normalization functions produce positive
weights satisfying
\begin{equation}
    \sum_{i=1}^{N}p_i
    =
    \sum_{i=1}^{N}q_i
    =
    1.
\end{equation}

\paragraph{Order preservation.}
The exponential and sigmoid functions are
strictly increasing.
In particular,
\begin{equation}
    \sigma'(z)
    =
    \sigma(z)[1-\sigma(z)]>0
\end{equation}
for every finite $z$.
Since the denominators are shared across all
evidence within each normalization,
\begin{equation}
    z_i>z_j
    \quad\Longrightarrow\quad
    p_i>p_j,\quad q_i>q_j.
\end{equation}
Thus, normalized sigmoid preserves the relative
ordering of evidence for a fixed logit vector.

\paragraph{Moderation of relative competition.}
For any pair of logits satisfying $z_i>z_j$,
softmax gives
\begin{equation}
    \frac{p_i}{p_j}
    =
    \exp(z_i-z_j).
\end{equation}
Using
\begin{equation}
    \sigma(z)
    =
    \frac{\exp(z)}{1+\exp(z)},
\end{equation}
the corresponding normalized sigmoid ratio is
\begin{align}
    \frac{q_i}{q_j}
    &=
    \frac{\sigma(z_i)}{\sigma(z_j)}
    \notag\\
    &=
    \exp(z_i-z_j)
    \frac{1+\exp(z_j)}
         {1+\exp(z_i)}.
\end{align}
Since $z_i>z_j$,
\begin{equation}
    0<
    \frac{1+\exp(z_j)}
         {1+\exp(z_i)}
    <1.
\end{equation}
Together with order preservation, this gives
\begin{equation}
    \boxed{
        1<
        \frac{q_i}{q_j}
        <
        \frac{p_i}{p_j}
    }.
\label{eq:app_competition_moderation}
\end{equation}
Normalized sigmoid therefore moderates the
relative weight disparity without reversing
the evidence ordering.

\paragraph{Response-dependent competition sensitivity.}
The logarithmic weight ratio under softmax is
\begin{equation}
    \log\frac{p_i}{p_j}
    =
    z_i-z_j.
\end{equation}
Hence, for $i\neq j$,
\begin{equation}
    \frac{\partial}{\partial z_i}
    \log\frac{p_i}{p_j}
    =
    1.
\end{equation}
For normalized sigmoid,
\begin{equation}
    \log\frac{q_i}{q_j}
    =
    \log\sigma(z_i)-\log\sigma(z_j).
\end{equation}
Its corresponding derivative is
\begin{align}
    \frac{\partial}{\partial z_i}
    \log\frac{q_i}{q_j}
    &=
    \frac{\sigma'(z_i)}{\sigma(z_i)}
    \notag\\
    &=
    1-\sigma(z_i).
\end{align}
Therefore, the relative competition sensitivity
depends on the evidence response itself and
decreases as its logit increases.

\paragraph{Ordered redistribution of attention weights.}
Using the identity
\begin{equation}
    \sigma(z_i)
    =
    \exp(z_i)[1-\sigma(z_i)],
\end{equation}
define
\begin{equation}
    r_i=1-\sigma(z_i).
\end{equation}
The normalized sigmoid weights can be rewritten
as
\begin{align}
    q_i
    &=
    \frac{\exp(z_i)r_i}
    {\sum_j\exp(z_j)r_j}
    \notag\\
    &=
    \frac{p_ir_i}{\sum_jp_jr_j}.
\end{align}
Consequently,
\begin{equation}
    \frac{q_i}{p_i}
    =
    \frac{r_i}{\sum_jp_jr_j}.
\label{eq:app_weight_ratio}
\end{equation}
Since
\begin{equation}
    r_i'
    =
    -\sigma(z_i)[1-\sigma(z_i)]<0,
\end{equation}
the ratio in Eq.~\eqref{eq:app_weight_ratio}
strictly decreases with the logit when comparing
different evidence in a common logit vector.

Let
\begin{equation}
    \mathcal{I}_+
    =
    \{i:q_i>p_i\},
    \qquad
    \mathcal{I}_-
    =
    \{i:q_i<p_i\}.
\end{equation}
For any $i\in\mathcal{I}_-$ and
$j\in\mathcal{I}_+$, we have
\begin{equation}
    \frac{q_i}{p_i}
    <
    1
    <
    \frac{q_j}{p_j}.
\end{equation}
Equation~\eqref{eq:app_weight_ratio} then implies
$r_i<r_j$, and therefore $z_i>z_j$.

By order preservation,
\begin{equation}
    q_i>q_j.
\end{equation}
Combining these inequalities yields
\begin{equation}
    \boxed{
        p_i>q_i>q_j>p_j
    }.
\label{eq:app_ordered_redistribution}
\end{equation}
Thus, every weight-donating evidence has a higher
logit than every weight-receiving evidence.
This ordered redistribution property provides
the basis for the directional residual error
analysis below.

\subsection{Proof of Safety-Critical Residual Error Reduction}
\label{app:proof_safety_error}

We provide the complete proof of
Proposition~\ref{prop:safety_error_reduction}.

\paragraph{Directional residual decomposition.}
Recall the safety-critical directional error
\begin{equation}
    E_{k,\mathcal{N}}^{(T)}
    =
    -\nabla_\tau g_k(\tau^*,X)^\top
    (\hat{\tau}_{\mathcal{N}}^{(T)}-\tau^*),
\end{equation}
where $\mathcal{N}\in\{S,G\}$ denotes softmax
or normalized sigmoid.

From the local evidence model,
\begin{equation}
    \hat{\tau}_{\mathcal{N}}^{(T)}-\tau^*
    =
    -\sum_{i=1}^{N}
    e_{i,\mathcal{N}}^{(T)}\phi_i(X).
\end{equation}
Using Eq.~\eqref{eq:app_residual_closed_form},
\begin{equation}
    e_{i,\mathcal{N}}^{(T)}
    =
    D_T(a_i^{\mathcal{N}})
    e_{i,\mathcal{N}}^{(0)}.
\end{equation}
Substitution gives
\begin{align}
    E_{k,\mathcal{N}}^{(T)}
    &=
    \sum_{i=1}^{N}
    \phi_i(X)
    \nabla_\tau g_k(\tau^*,X)^\top
    e_{i,\mathcal{N}}^{(0)}
    D_T(a_i^{\mathcal{N}})
    \notag\\
    &=
    \sum_{i=1}^{N}
    w_{ki,\mathcal{N}}
    D_T(a_i^{\mathcal{N}}),
\end{align}
where
\begin{equation}
    w_{ki,\mathcal{N}}
    =
    \phi_i(X)
    \nabla_\tau g_k(\tau^*,X)^\top
    e_{i,\mathcal{N}}^{(0)}.
\end{equation}

Under common initial effective residual errors,
\begin{equation}
    e_{i,S}^{(0)}
    =
    e_{i,G}^{(0)},
\end{equation}
the signed directional coefficients satisfy
\begin{equation}
    w_{ki,S}
    =
    w_{ki,G}
    =
    w_{ki}.
\end{equation}
The directional error difference is therefore
\begin{equation}
    \Delta E_k^{(T)}
    =
    E_{k,S}^{(T)}-E_{k,G}^{(T)}
    =
    \sum_{i=1}^{N}
    w_{ki}
    [D_T(p_i)-D_T(q_i)].
\end{equation}

\paragraph{Contribution of weight-receiving evidence.}
Partitioning evidence into the receiving and
donating sets gives
\begin{align}
    \Delta E_k^{(T)}
    &=
    \sum_{i\in\mathcal{I}_+}
    w_{ki}[D_T(p_i)-D_T(q_i)]
    \notag\\
    &\quad+
    \sum_{i\in\mathcal{I}_-}
    w_{ki}[D_T(p_i)-D_T(q_i)].
\label{eq:app_directional_partition}
\end{align}
For $T\geq 1$, $D_T(a)$ is strictly decreasing
throughout the admissible interval.
For $i\in\mathcal{I}_+$,
\begin{equation}
    q_i>p_i
    \quad\Longrightarrow\quad
    D_T(p_i)>D_T(q_i).
\end{equation}
By the assumptions of the proposition,
\begin{equation}
    w_{ki}\geq0,
    \qquad
    i\in\mathcal{I}_+,
\end{equation}
and there exists at least one
$j\in\mathcal{I}_+$ with $w_{kj}>0$.
Hence,
\begin{equation}
\begin{aligned}
    &\sum_{i\in\mathcal{I}_+}
    w_{ki}[D_T(p_i)-D_T(q_i)]\\
    &\qquad\geq
    w_{kj}[D_T(p_j)-D_T(q_j)]>0.
\end{aligned}
\label{eq:app_receiving_bound}
\end{equation}

\paragraph{Contribution of weight-donating evidence.}
For any $i\in\mathcal{I}_-$,
\begin{equation}
    p_i>q_i,
\end{equation}
and consequently
\begin{equation}
    -D_T(q_i)
    \leq
    D_T(p_i)-D_T(q_i)
    <0.
\end{equation}
For an arbitrary signed coefficient $w_{ki}$,
we therefore have
\begin{equation}
    w_{ki}[D_T(p_i)-D_T(q_i)]
    \geq
    -|w_{ki}|D_T(q_i).
\end{equation}
Define
\begin{equation}
    a_H=\min_{i\in\mathcal{I}_-}q_i,
    \qquad
    W_H=\sum_{i\in\mathcal{I}_-}|w_{ki}|.
\end{equation}
The donating set is nonempty because both
normalizations sum to one and the receiving
set is nonempty.

Since $q_i\geq a_H$,
\begin{equation}
    D_T(q_i)\leq D_T(a_H).
\end{equation}
Thus,
\begin{equation}
\begin{aligned}
    &\sum_{i\in\mathcal{I}_-}
    w_{ki}[D_T(p_i)-D_T(q_i)]\\
    &\qquad\geq
    -W_HD_T(a_H).
\end{aligned}
\label{eq:app_donating_bound}
\end{equation}

\paragraph{Finite-step directional improvement.}
Combining
Eqs.~\eqref{eq:app_receiving_bound}
and~\eqref{eq:app_donating_bound}
with Eq.~\eqref{eq:app_directional_partition}
gives
\begin{equation}
\begin{aligned}
    \Delta E_k^{(T)}
    \geq{}&
    w_{kj}[D_T(p_j)-D_T(q_j)]\\
    &-W_HD_T(a_H).
\end{aligned}
\label{eq:app_safety_lower_bound}
\end{equation}

From the ordered redistribution property in
Eq.~\eqref{eq:app_ordered_redistribution},
\begin{equation}
    a_H>q_j>p_j.
\end{equation}
Let
\begin{equation}
    \alpha
    =
    \frac{1-\eta q_j^2}
         {1-\eta p_j^2},
    \qquad
    \beta
    =
    \frac{1-\eta a_H^2}
         {1-\eta p_j^2}.
\end{equation}
Under the learning rate conditions of
Lemma~\ref{lem:asymmetric_learning},
\begin{equation}
    0<\beta<\alpha<1.
\end{equation}
The residual attenuation factors satisfy
\begin{align}
    D_T(q_j)
    &=D_T(p_j)\alpha^T,\\
    D_T(a_H)
    &=D_T(p_j)\beta^T.
\end{align}
Equation~\eqref{eq:app_safety_lower_bound}
can therefore be rewritten as
\begin{equation}
    \boxed{
    \Delta E_k^{(T)}
    \geq
    D_T(p_j)
    \left[
        w_{kj}(1-\alpha^T)
        -W_H\beta^T
    \right]
    }.
\label{eq:app_normalized_lower_bound}
\end{equation}

Since $\alpha,\beta\in(0,1)$,
\begin{equation}
    \lim_{T\rightarrow\infty}\alpha^T
    =
    \lim_{T\rightarrow\infty}\beta^T
    =
    0.
\end{equation}
It follows that
\begin{equation}
    \lim_{T\rightarrow\infty}
    \left[
        w_{kj}(1-\alpha^T)-W_H\beta^T
    \right]
    =
    w_{kj}>0.
\end{equation}
Therefore, there exists a finite $T_0$ such that
for every integer $T>T_0$,
\begin{equation}
    w_{kj}(1-\alpha^T)-W_H\beta^T>0.
\end{equation}
Because $D_T(p_j)>0$ for every finite $T$,
Eq.~\eqref{eq:app_normalized_lower_bound}
establishes
\begin{equation}
    E_{k,G}^{(T)}
    <
    E_{k,S}^{(T)}.
\end{equation}
This completes the proof of
Proposition~\ref{prop:safety_error_reduction}.
\hfill$\square$

\paragraph{An explicit sufficient training horizon.}
The proof also yields an explicit sufficient
condition on the training horizon.
For $W_H>0$, consider
\begin{equation}
    \alpha^T<\frac{1}{2},
    \qquad
    W_H\beta^T<\frac{w_{kj}}{2}.
\end{equation}
These conditions hold whenever
\begin{equation}
    T>
    \max
    \left\{
        \frac{\log 2}{-\log\alpha},
        \frac{\log(2W_H/w_{kj})}{-\log\beta}
    \right\}.
\label{eq:app_explicit_horizon}
\end{equation}
Under Eq.~\eqref{eq:app_explicit_horizon},
\begin{equation}
\begin{aligned}
    w_{kj}(1-\alpha^T)-W_H\beta^T
    &>
    \frac{w_{kj}}{2}
    -\frac{w_{kj}}{2}\\
    &=0.
\end{aligned}
\end{equation}
When $W_H=0$, the bound is already strictly
positive for every integer $T\geq1$.

Equation~\eqref{eq:app_explicit_horizon} provides
a sufficient, rather than necessary, training
horizon for the directional improvement under
the local learning model.

\paragraph{Connection to safety boundary recovery.}
For completeness, consider a differentiable
constraint function $g_k(\tau,X)$ whose
gradient is $L_k$-Lipschitz continuous along
the segment between the reference and
predicted trajectories.

Writing
\begin{equation}
    \delta_{\mathcal{N}}
    =
    \hat{\tau}_{\mathcal{N}}-\tau^*,
\end{equation}
the first-order expansion gives
\begin{equation}
    g_k(\hat{\tau}_{\mathcal{N}},X)
    =
    m_k^*
    -
    E_{k,\mathcal{N}}^{(T)}
    +
    R_{k,\mathcal{N}},
\end{equation}
where $m_k^*=g_k(\tau^*,X)$.
By the fundamental theorem of calculus,
\begin{align}
    R_{k,\mathcal{N}}
    =
    \int_0^1
    &\left[
        \nabla_\tau g_k
        (\tau^*+s\delta_{\mathcal{N}},X)
        -
        \nabla_\tau g_k(\tau^*,X)
    \right]^\top
    \notag\\
    &\cdot\delta_{\mathcal{N}}\,ds.
\end{align}
The Lipschitz condition gives
\begin{align}
    |R_{k,\mathcal{N}}|
    &\leq
    \int_0^1
    L_ks\|\delta_{\mathcal{N}}\|_2^2\,ds
    \notag\\
    &=
    \frac{L_k}{2}
    \|\delta_{\mathcal{N}}\|_2^2
    =
    C_{k,\mathcal{N}}.
\end{align}
Consequently,
\begin{align}
    g_k(\hat{\tau}_G,X)
    &\geq
    m_k^*-E_{k,G}^{(T)}-C_{k,G},\\
    g_k(\hat{\tau}_S,X)
    &\leq
    m_k^*-E_{k,S}^{(T)}+C_{k,S}.
\end{align}
If the additional margin condition
\begin{equation}
    E_{k,G}^{(T)}+C_{k,G}
    \leq m_k^*
    <
    E_{k,S}^{(T)}-C_{k,S}
\end{equation}
holds, then
\begin{equation}
    g_k(\hat{\tau}_G,X)\geq0,
    \qquad
    g_k(\hat{\tau}_S,X)<0.
\end{equation}
This establishes the constraint-level recovery
condition in
Corollary~\ref{cor:safety_boundary}.

\subsection{Learning Dynamics with Correlated Evidence}
\label{app:correlated_evidence}

The local learning model in the main paper uses
orthonormal feature bases to isolate the effect
of attention weighting on individual evidence.
Here, we extend the analysis to correlated
feature bases.

\paragraph{Generalized fitting objective.}
Define the feature vector
\begin{equation}
    \phi(X)
    =
    [\phi_1(X),\ldots,\phi_N(X)]^\top
\end{equation}
and the Gram matrix
\begin{equation}
    G
    =
    \mathbb{E}_X
    [\phi(X)\phi(X)^\top].
\end{equation}
By construction, $G$ is symmetric positive
semidefinite, since for every
$x\in\mathbb{R}^{N}$,
\begin{equation}
    x^\top Gx
    =
    \mathbb{E}_X[(x^\top\phi(X))^2]
    \geq0.
\end{equation}

For clarity, we consider a scalar output.
The vector-valued planning problem admits
the same dynamics independently for each
output dimension.

Define
\begin{equation}
    A
    =
    \operatorname{diag}(a_1,\ldots,a_N),
\end{equation}
together with the coefficient vectors
$b,\theta\in\mathbb{R}^{N}$.
The reference and predicted outputs are
\begin{equation}
    \tau^*(X)=b^\top\phi(X),
    \qquad
    \hat{\tau}(X)=\theta^\top A\phi(X).
\end{equation}
The fitting loss becomes
\begin{align}
    \mathcal{L}(\theta)
    &=
    \frac{1}{2}
    \mathbb{E}_X
    \left[
        ((b-A\theta)^\top\phi(X))^2
    \right]
    \notag\\
    &=
    \frac{1}{2}
    (b-A\theta)^\top
    G(b-A\theta).
\label{eq:app_correlated_loss}
\end{align}

\paragraph{Coupled residual dynamics.}
Let
\begin{equation}
    e^{(t)}
    =
    b-A\theta^{(t)}.
\end{equation}
Differentiating
Eq.~\eqref{eq:app_correlated_loss}
gives
\begin{equation}
    \nabla_\theta\mathcal{L}
    =
    -AGe^{(t)}.
\end{equation}
The gradient descent update is
\begin{equation}
    \theta^{(t+1)}
    =
    \theta^{(t)}
    +\eta AGe^{(t)}.
\end{equation}
Thus,
\begin{align}
    e^{(t+1)}
    &=
    b-A\theta^{(t+1)}
    \notag\\
    &=
    e^{(t)}-\eta A^2Ge^{(t)}
    \notag\\
    &=
    (I-\eta A^2G)e^{(t)}.
\end{align}
By recursion,
\begin{equation}
    \boxed{
        e^{(T)}
        =
        (I-\eta A^2G)^T e^{(0)}
    }.
\label{eq:app_correlated_residual}
\end{equation}
Here, the superscript $T$ on the transition
matrix denotes its $T$-th power.

Unlike the orthonormal case, the residual
dynamics are coupled through the off-diagonal
elements of $G$.

\paragraph{Spectral characterization.}
Since all attention weights are positive,
$A$ is invertible.
Define the transformed residual
\begin{equation}
    u^{(t)}
    =
    A^{-1}e^{(t)}.
\end{equation}
Its evolution satisfies
\begin{align}
    u^{(t+1)}
    &=
    A^{-1}(I-\eta A^2G)e^{(t)}
    \notag\\
    &=
    (I-\eta AGA)u^{(t)}.
\end{align}
Let
\begin{equation}
    M=AGA.
\end{equation}
The matrix $M$ is symmetric positive
semidefinite, because
\begin{equation}
    x^\top Mx
    =
    (Ax)^\top G(Ax)
    \geq0.
\end{equation}
It therefore admits the eigendecomposition
\begin{equation}
    M=U\Lambda U^\top,
\end{equation}
where
\begin{equation}
    \Lambda
    =
    \operatorname{diag}
    (\lambda_1,\ldots,\lambda_N),
    \qquad
    \lambda_\ell\geq0.
\end{equation}

The transformed residual after $T$ steps is
\begin{equation}
    u^{(T)}
    =
    U(I-\eta\Lambda)^T
    U^\top u^{(0)}.
\label{eq:app_spectral_dynamics}
\end{equation}
Equivalently,
\begin{equation}
    e^{(T)}
    =
    AU(I-\eta\Lambda)^T
    U^\top A^{-1}e^{(0)}.
\end{equation}

Let $U_\ell$ denote the $\ell$-th eigenvector.
The corresponding learning mode evolves as
\begin{equation}
    U_\ell^\top u^{(T)}
    =
    (1-\eta\lambda_\ell)^T
    U_\ell^\top u^{(0)}.
\end{equation}
Thus, each positive-eigenvalue learning mode
contracts whenever
\begin{equation}
    0<\eta\lambda_\ell<2.
\end{equation}

For a positive definite Gram matrix and
$0<\eta<1/\lambda_{\max}(M)$,
all modes decay without oscillation and
\begin{equation}
    \|u^{(T)}\|_2
    \leq
    (1-\eta\lambda_{\min}(M))^T
    \|u^{(0)}\|_2.
\end{equation}
If $G$ is singular, the zero-eigenvalue modes
remain unchanged in the transformed coordinates,
while the positive-eigenvalue modes contract.

The fitting objective can also be expressed as
\begin{equation}
    \mathcal{L}^{(T)}
    =
    \frac{1}{2}
    \sum_{\ell=1}^{N}
    \lambda_\ell
    (1-\eta\lambda_\ell)^{2T}
    (U_\ell^\top u^{(0)})^2.
\end{equation}
Hence, under the stable learning rate condition,
the fitting loss converges to zero even when
$G$ contains null directions.

\paragraph{Connection to independent evidence learning.}
When the feature bases are orthonormal,
\begin{equation}
    G=I,
\end{equation}
and consequently
\begin{equation}
    M=AGA=A^2.
\end{equation}
Equation~\eqref{eq:app_correlated_residual}
reduces to
\begin{equation}
    e^{(T)}
    =
    (I-\eta A^2)^T e^{(0)}.
\end{equation}
For each evidence, we recover
\begin{equation}
    e_i^{(T)}
    =
    (1-\eta a_i^2)^T e_i^{(0)},
\end{equation}
which is precisely the independent residual
dynamics in
Lemma~\ref{lem:asymmetric_learning}.

The generalized analysis reveals that attention
weighting influences both individual evidence
convergence and the coupled learning modes
induced by feature correlations.
In the correlated setting, these effects are
governed jointly by the attention weights and
the feature Gram matrix.

\subsection{Derivation of Second-Order Evidence Aggregation}
\label{app:second_order_derivation}

We provide the detailed mathematical derivation
underlying the second-order aggregation in
Section~\ref{sec:second_order_aggregation}.

\paragraph{Weighted first- and second-order moments.}
Let $v_i\in\mathbb{R}^{d}$ denote evidence
representations with normalized nonnegative
attention weights:
\begin{equation}
    a_i\geq0,
    \qquad
    \sum_{i=1}^{N}a_i=1.
\end{equation}
Their weighted mean is
\begin{equation}
    \mu=\sum_{i=1}^{N}a_iv_i.
\end{equation}
Define the centered representation
\begin{equation}
    \delta_i=v_i-\mu.
\end{equation}
The weighted centered mean satisfies
\begin{align}
    \sum_{i=1}^{N}a_i\delta_i
    &=
    \sum_{i=1}^{N}a_iv_i
    -
    \mu\sum_{i=1}^{N}a_i
    \notag\\
    &=\mu-\mu=0.
\end{align}
The weighted covariance is
\begin{equation}
    \Sigma
    =
    \sum_{i=1}^{N}a_i\delta_i\delta_i^\top.
\end{equation}
Expanding this expression yields
\begin{align}
    \Sigma
    &=
    \sum_i a_i(v_i-\mu)(v_i-\mu)^\top
    \notag\\
    &=
    \sum_i a_iv_iv_i^\top
    -
    \left(\sum_i a_iv_i\right)\mu^\top
    \notag\\
    &\quad
    -
    \mu\left(\sum_i a_iv_i\right)^\top
    +
    \left(\sum_i a_i\right)\mu\mu^\top
    \notag\\
    &=
    \sum_i a_iv_iv_i^\top-\mu\mu^\top.
\label{eq:app_covariance_moment}
\end{align}

\paragraph{Second-order nonlinear response.}
Consider a scalar response function
$f:\mathbb{R}^{d}\rightarrow\mathbb{R}$
that is twice continuously differentiable
on an open neighborhood containing each
line segment between $\mu$ and $v_i$.
A second-order Taylor expansion gives
\begin{equation}
\begin{aligned}
    f(v_i)
    ={}&
    f(\mu)
    +
    \nabla f(\mu)^\top\delta_i\\
    &+
    \frac{1}{2}
    \delta_i^\top H_f(\mu)\delta_i
    +
    R_i.
\end{aligned}
\end{equation}
Taking the attention-weighted sum,
\begin{align}
    \sum_i a_if(v_i)
    &=
    f(\mu)\sum_i a_i
    +
    \nabla f(\mu)^\top\sum_i a_i\delta_i
    \notag\\
    &\quad
    +
    \frac{1}{2}
    \sum_i a_i
    \delta_i^\top H_f(\mu)\delta_i
    +
    \sum_i a_iR_i.
\end{align}
Using the normalized weights and the vanishing
centered first moment, we obtain
\begin{equation}
    \sum_i a_if(v_i)
    =
    f(\mu)
    +
    \frac{1}{2}
    \sum_i a_i
    \delta_i^\top H_f(\mu)\delta_i
    +
    \sum_i a_iR_i.
\end{equation}
For each centered evidence vector,
\begin{equation}
    \delta_i^\top H_f(\mu)\delta_i
    =
    \operatorname{Tr}
    \left(
        H_f(\mu)\delta_i\delta_i^\top
    \right).
\end{equation}
By linearity of the trace operator,
\begin{align}
    \sum_i a_i
    \delta_i^\top H_f(\mu)\delta_i
    &=
    \operatorname{Tr}
    \left(
        H_f(\mu)
        \sum_i a_i\delta_i\delta_i^\top
    \right)
    \notag\\
    &=
    \operatorname{Tr}(H_f(\mu)\Sigma).
\end{align}
Therefore,
\begin{equation}
    \boxed{
    \sum_i a_if(v_i)
    =
    f(\mu)
    +
    \frac{1}{2}
    \operatorname{Tr}(H_f(\mu)\Sigma)
    +
    \sum_i a_iR_i
    }.
\label{eq:app_taylor_covariance}
\end{equation}
The covariance determines the second-order
correction to the nonlinear response evaluated
at the weighted mean.

\paragraph{Higher-order remainder bound.}
Suppose additionally that the Hessian of $f$
is $L_H$-Lipschitz continuous along the
relevant line segments:
\begin{equation}
    \|H_f(x)-H_f(y)\|_2
    \leq L_H\|x-y\|_2.
\end{equation}
The integral form of the Taylor remainder gives
\begin{equation}
\begin{aligned}
    R_i
    =
    \int_0^1(1-s)\,
    \delta_i^\top
    [&H_f(\mu+s\delta_i)\\
     &-H_f(\mu)]
    \delta_i\,ds.
\end{aligned}
\end{equation}
Taking absolute values yields
\begin{align}
    |R_i|
    &\leq
    \int_0^1(1-s)
    \|\delta_i\|_2^2
    \|H_f(\mu+s\delta_i)-H_f(\mu)\|_2
    \,ds
    \notag\\
    &\leq
    L_H\|\delta_i\|_2^3
    \int_0^1 s(1-s)\,ds
    \notag\\
    &=
    \frac{L_H}{6}\|\delta_i\|_2^3.
\end{align}
Since $a_i\geq0$,
\begin{equation}
    \boxed{
    \left|\sum_i a_iR_i\right|
    \leq
    \frac{L_H}{6}
    \sum_i a_i\|v_i-\mu\|_2^3
    }.
\label{eq:app_taylor_remainder}
\end{equation}
Consequently, the accuracy of the second-order
approximation is controlled by the local Hessian
variation and the weighted third absolute
central moment.

For quadratic response functions, the Hessian
is constant and the remainder vanishes.
In this case,
Eq.~\eqref{eq:app_taylor_covariance}
is exact.

\paragraph{Pairwise interpretation of covariance.}
Consider the weighted pairwise difference matrix
\begin{equation}
    P
    =
    \frac{1}{2}
    \sum_{i=1}^{N}
    \sum_{j=1}^{N}
    a_ia_j(v_i-v_j)(v_i-v_j)^\top.
\end{equation}
Expanding the outer product,
\begin{align}
    P
    &=
    \frac{1}{2}
    \sum_{i,j}a_ia_j
    \left(
        v_iv_i^\top+v_jv_j^\top
        -v_iv_j^\top-v_jv_i^\top
    \right)
    \notag\\
    &=
    \frac{1}{2}
    \left[
        2\sum_i a_iv_iv_i^\top
        -
        2
        \left(\sum_i a_iv_i\right)
        \left(\sum_j a_jv_j\right)^\top
    \right]
    \notag\\
    &=
    \sum_i a_iv_iv_i^\top-\mu\mu^\top.
\end{align}
Combining this result with
Eq.~\eqref{eq:app_covariance_moment}
gives
\begin{equation}
    \boxed{
        \Sigma
        =
        \frac{1}{2}
        \sum_{i,j}a_ia_j
        (v_i-v_j)(v_i-v_j)^\top
    }.
\end{equation}
This equivalence connects covariance to
weighted pairwise differences among evidence
representations.

\paragraph{Positive semidefiniteness.}
For any vector $x\in\mathbb{R}^{d}$,
\begin{align}
    x^\top\Sigma x
    &=
    \sum_i a_i
    x^\top\delta_i\delta_i^\top x
    \notag\\
    &=
    \sum_i a_i(x^\top\delta_i)^2
    \geq0.
\end{align}
Therefore, $\Sigma$ is symmetric positive
semidefinite.

Its diagonal entries describe the weighted
dispersion of individual feature dimensions,
while its off-diagonal entries capture
cross-dimensional covariance.
Together, the weighted mean and covariance
provide complementary first- and second-order
descriptions of evidence for nonlinear
response modeling.

\section{Implementation Details}
\label{app:implementation}

\subsection{Model Architecture}
\label{app:model_architecture}

\paragraph{Base planner.}
We build Multi-Evidence Attention (MEA) upon
the direct trajectory planning architecture
of Drive-JEPA \citep{Wang2026DriveJEPA}.
The planner takes front-view visual observations
and ego-state information as inputs and directly
predicts a future driving trajectory.

The visual backbone is based on a V-JEPA ViT-L
encoder. Visual representations are projected
into the feature space of the planning
Transformer, where visual evidence is combined
with the ego-state representation.

The planning memory contains 128 visual tokens
and one ego-state token, resulting in a total
of 129 memory tokens. Eight planning queries
are used to predict future waypoints.
The planning decoder consists of three
Transformer layers.

The predicted trajectory is represented as
\begin{equation}
    \hat{\tau}
    =
    \{
        (\hat{x}_t,\hat{y}_t,\hat{\psi}_t)
    \}_{t=1}^{8},
\end{equation}
where $\hat{x}_t$ and $\hat{y}_t$ denote the
predicted position in the ego coordinate
system and $\hat{\psi}_t$ denotes the
predicted heading.

MEA retains the original direct trajectory
prediction framework and modifies the attention
computations within the planning Transformer.
The visual input protocol and trajectory output
representation remain unchanged.

\subsection{Implementation of Multi-Evidence Attention}
\label{app:mea_implementation}

\paragraph{Multi-evidence normalization.}
For each attention head, let
$Q\in\mathbb{R}^{N_q\times d_h}$,
$K\in\mathbb{R}^{N_k\times d_h}$,
and $V\in\mathbb{R}^{N_k\times d_h}$
denote the query, key, and value matrices,
respectively, where $d_h$ is the head dimension.

The attention logits are computed as
\begin{equation}
    Z
    =
    \frac{QK^\top}{\sqrt{d_h}}.
\end{equation}
Standard softmax attention normalizes each row
of $Z$ through
\begin{equation}
    A_{ij}^{S}
    =
    \frac{\exp(Z_{ij})}
         {\sum_{k=1}^{N_k}\exp(Z_{ik})}.
\end{equation}
MEA replaces this normalization with
\begin{equation}
    A_{ij}^{G}
    =
    \frac{\sigma(Z_{ij})}
         {\sum_{k=1}^{N_k}\sigma(Z_{ik})},
\end{equation}
where the normalization is performed independently
for each query and attention head along the
key-token dimension.

The corresponding first-order aggregation is
\begin{equation}
    H= A^{G}V.
\end{equation}

In our final configuration, multi-evidence
normalization is applied to the attention
computations of both the encoder and decoder
within the planning Transformer.

The normalization modification retains the
original query, key, and value projections,
as well as the subsequent output projection,
residual connections, normalization layers,
and feed-forward networks.

\paragraph{Second-order evidence aggregation.}
For a given planning query and attention head,
let $a_i$ denote the normalized weight associated
with the value representation $v_i$.
The first-order representation is
\begin{equation}
    \mu
    =
    \sum_{i=1}^{N_k}a_iv_i.
\end{equation}
The corresponding weighted covariance is
computed as
\begin{equation}
    \Sigma
    =
    \sum_{i=1}^{N_k}
    a_i(v_i-\mu)(v_i-\mu)^\top.
\end{equation}
Using the equivalent raw-moment formulation
derived in Appendix~\ref{app:second_order_derivation},
we have
\begin{equation}
    \Sigma
    =
    \sum_{i=1}^{N_k}a_iv_iv_i^\top
    -
    \mu\mu^\top.
\end{equation}

Unlike diagonal variance aggregation, the full
covariance retains both the diagonal and
off-diagonal entries, thereby preserving
cross-dimensional second-order statistics.

The covariance-enhanced representation is
formulated as
\begin{equation}
    h_{\mathrm{MEA}}
    =
    \mu+\gamma\mathcal{P}(\Sigma),
\end{equation}
where $\mathcal{P}$ maps the covariance
representation into the attention output space
and $\gamma$ controls its contribution.

% TODO:
% Verify the exact implementation against the final
% 90.5 PDMS / 33.5 EPDMS checkpoint.
%
% Specify:
% 1. Whether covariance is computed per head or
%    after concatenating attention heads.
% 2. The covariance vectorization/projection method.
% 3. Whether gamma is fixed or learnable.
% 4. The exact layer containing covariance aggregation.
% 5. Any numerical stabilization or normalization.

Our final configuration applies full covariance
aggregation only in one attention layer of the
planning decoder. The encoder uses Sigmoid-L1
normalization without covariance aggregation.

\subsection{Training Configurations}
\label{app:training_configurations}

\paragraph{Training strategy.}
MEA is trained in two stages.
In the first stage, we initialize the planner from
the pretrained Drive-JEPA checkpoint and optimize
the planning network with multi-evidence normalization,
while keeping the visual backbone frozen.
In the second stage, we initialize the covariance-enhanced
planner from the epoch-12 Sigmoid-L1 checkpoint and
zero-initialize the covariance projection.
Only the covariance projection is optimized, while
the visual backbone and the original planner remain
frozen. We use AdamW with
$(\beta_1,\beta_2)=(0.9,0.999)$ for the second stage.
The detailed training configurations are summarized
in Table~\ref{tab:training_configuration}.
% TODO:
% Confirm the initialization of the final covariance
% variant: original baseline or trained Sigmoid-L1.
% Confirm the exact frozen and trainable modules.
% Confirm the trajectory-loss implementation and
% its hyperparameters.

The training configurations are summarized in
Table~\ref{tab:training_configuration}.

\begin{table}[!htb]
    \centering
    \caption{
    Training configurations for multi-evidence
    normalization and second-order evidence aggregation.
    }
    \label{tab:training_configuration}
    \small
    \setlength{\tabcolsep}{8pt}
    \renewcommand{\arraystretch}{1.15}

    \begin{tabularx}{\linewidth}{@{}lXX@{}}
        \toprule
        Configuration
        & Sigmoid-L1 Planner
        & Full Covariance Branch \\
        \midrule

        Initialization
        & Pretrained Drive-JEPA planner
        & Epoch-12 Sigmoid-L1 planner,
          zero-initialized covariance projection \\

        Trainable modules
        & Planning Transformer and prediction head
        & Covariance projection only \\

        Frozen modules
        & Visual backbone
        & Visual backbone and original planner \\

        Optimizer
        & Adam
        & AdamW \\

        Peak learning rate
        & $1\times10^{-4}$
        & $5\times10^{-3}$ \\

        Minimum learning rate
        & $1\times10^{-6}$
        & $5\times10^{-5}$ \\

        Learning rate schedule
        & Cosine annealing ($T_{\max}=15$)
        & Linear warmup (5\%), followed by cosine decay \\

        Training epochs
        & 15
        & 15 \\

        Checkpoint selection
        & Epoch 12
        & Trajectory L1 loss on held-out data \\

        Batch size
        & 64
        & 256 \\

        Weight decay
        & 0
        & $1\times10^{-4}$ \\

        Gradient clipping
        & Global norm of 1.0
        & Global norm of 1.0 \\

        Training precision
        & BF16 mixed precision
        & BF16 mixed precision,
          FP32 covariance computation \\

        Random seed
        & 0
        & 130363 \\

        Additional seeds
        & Not applicable
        & 71839, 155921 \\

        Training hardware
        & \multicolumn{2}{c}{
            NVIDIA RTX PRO 6000 Blackwell Server Edition (1 GPU)
          } \\

        \bottomrule
    \end{tabularx}
\end{table}

\subsection{Evaluation Protocols}
\label{app:evaluation_protocols}

\paragraph{NAVSIM.}
We evaluate standard planning performance on
the NAVSIM navtest benchmark
\citep{dauner2024navsim}, which contains
12,146 evaluation scenes.
The planner directly predicts an ego trajectory
from the observed scene and ego-state information.

Planning performance is measured using the
PDM Score (PDMS), which evaluates multiple
aspects of driving behavior, including collision
avoidance, drivable-area compliance, time to
collision, driving comfort, and ego progress.

In addition to the aggregate planning score,
we analyze individual scenes to characterize
the distribution of planning improvements
and changes in critical failure rates.

\paragraph{Navhard.}
We additionally evaluate the proposed planner
using the two-stage Navhard benchmark.
The evaluation assesses planning performance
under challenging driving conditions and
subsequent scene states.

We report the final Extended PDM Score (EPDMS)
obtained from the benchmark evaluation protocol.
The proposed model maintains its direct
trajectory prediction formulation during
evaluation.

For comparison across planning paradigms,
the main experimental tables focus on
representative direct trajectory planning
methods rather than systems relying on
multiple trajectory proposals and subsequent
candidate selection.

% TODO:
% Add the NAVSIM v2 / Navhard benchmark citation.
% Confirm the exact evaluator version and split.
% Specify whether the same checkpoint is evaluated
% on NAVSIM and Navhard.
% Specify trajectory horizon and sampling interval.

\paragraph{Controlled mechanism analysis.}
To isolate the effect of attention normalization,
the mechanism analysis compares the reproduced
softmax planner with its Sigmoid-L1 counterpart,
without introducing covariance aggregation.

The complete MEA configuration is used for
the final benchmark comparison, whereas the
normalization-only configuration is used to
analyze evidence competition and scene-dependent
planning behavior.

\section{Supplementary Experimental Analysis}
\label{app:supplementary_experiments}

\subsection{Evidence Intervention Protocol}
\label{app:evidence_intervention}

We conduct evidence-level interventions to
investigate the relationship between attention
responses and driving decisions.
The experiments are performed on the trained
Sigmoid-L1 planner, corresponding to the
normalization-only configuration in
Table~\ref{tab:component_ablation}.

Model parameters remain fixed during the
intervention experiments.
The resulting trajectories are evaluated using
the same planning metric as the original
predictions.

\paragraph{Risk-related evidence.}
Risk-related visual tokens are associated with
traffic regions relevant to driving safety,
including road boundaries and surrounding
obstacles.

The spatial correspondence between visual
tokens and the front-view observation allows
us to identify evidence associated with these
regions.

% TODO:
% Specify the exact projection procedure,
% spatial grid resolution, risk masks,
% and token-selection rules used in the
% Figure 2 experiment.

To analyze evidence with different response
strengths, we divide the attention-ranked
memory tokens into three groups:
\begin{equation}
\begin{aligned}
    \mathcal{R}_1&=\{1,\ldots,5\},\\
    \mathcal{R}_2&=\{6,\ldots,32\},\\
    \mathcal{R}_3&=\{33,\ldots,129\}.
\end{aligned}
\end{equation}
The three groups correspond to dominant,
intermediate-ranked, and lower-ranked
evidence, respectively.

\paragraph{Value intervention.}
Given the original attention aggregation
\begin{equation}
    h
    =
    \sum_{i=1}^{N}a_iv_i,
\end{equation}
let $\mathcal{S}$ denote the selected evidence
set.
A multiplicative suppression of the selected
value contributions can be expressed as
\begin{equation}
    v_i'
    =
    \begin{cases}
        sv_i, & i\in\mathcal{S},\\
        v_i, & i\notin\mathcal{S},
    \end{cases}
\end{equation}
where $s\in[0,1]$ controls the suppression
strength.
With the attention weights held fixed, the
intervened representation becomes
\begin{align}
    h'
    &=
    \sum_{i=1}^{N}a_iv_i'
    \notag\\
    &=
    h-(1-s)\sum_{i\in\mathcal{S}}a_iv_i.
\label{eq:app_value_intervention}
\end{align}

The intervened representation is propagated
through the remaining planning network to
obtain a modified driving trajectory.

% TODO:
% Confirm that the Figure 2 experiment implements
% multiplicative Value suppression with fixed
% attention weights.
% Insert the actual suppression coefficient s
% and the intervened layer/head/query settings.

For each selected risk-related evidence set,
we compare its intervention effect with a
matched control within the corresponding
attention-rank group.

% TODO:
% Specify matching criteria, including rank
% tolerance, token count, feature contribution
% magnitude, and spatial conditions, as applicable.

\paragraph{Scene grouping and evaluation.}
We distinguish high-scoring and low-scoring
scenes according to their original planning
performance.
The high-scoring group contains scenes with
native PDMS of at least 90, while the
low-scoring group contains scenes with native
PDMS below 70.

For scene $n$, the intervention-induced
planning change is measured by
\begin{equation}
    \Delta P_n
    =
    P_n^{\mathrm{intervention}}
    -
    P_n^{\mathrm{native}},
\end{equation}
where $P_n$ denotes its planning score.

The mean intervention effect for an
evaluation group containing $M$ observations
is computed as
\begin{equation}
    \overline{\Delta P}
    =
    \frac{1}{M}
    \sum_{n=1}^{M}\Delta P_n.
\end{equation}

Risk-related and matched-control interventions
are evaluated under corresponding rank
conditions.

% TODO:
% Specify the resampling unit, confidence level,
% number of bootstrap repetitions, and the
% exact confidence interval estimator used
% for Figure 2.

\paragraph{Detailed intervention results.}
Table~\ref{tab:app_evidence_intervention}
provides the detailed numerical results
corresponding to Figure~\ref{fig:evidence_relevance}.

\begin{table}[!htb]
    \centering
    \caption{
    Evidence intervention results across different
    attention-rank groups.
    All score changes are reported in PDMS points.
    The scene counts are reported separately
    for each rank group.
    }
    \label{tab:app_evidence_intervention}
    \small
    \setlength{\tabcolsep}{6pt}

    \begin{tabular}{lcrrr}
        \toprule

        Scene group
        & Rank
        & $N$
        & Risk $\Delta$PDMS
        & Control $\Delta$PDMS \\

        \midrule

        High-score
        & 1--5
        & 153
        & $-11.9$
        & $-1.6$ \\

        High-score
        & 6--32
        & 153
        & $-1.6$
        & $-1.7$ \\

        High-score
        & 33--129
        & 153
        & $-0.9$
        & $-1.2$ \\

        \midrule

        Low-score
        & 1--5
        & 701
        & $+2.9$
        & $+2.0$ \\

        Low-score
        & 6--32
        & 702
        & $+1.8$
        & $+1.5$ \\

        Low-score
        & 33--129
        & 702
        & $+0.3$
        & $+0.3$ \\

        \bottomrule
    \end{tabular}
\end{table}

Suppressing dominant risk-related evidence
produces substantial performance degradation
in high-scoring scenes.
This observation indicates the importance
of dominant evidence for successful
driving decisions.

Interventions on intermediate-ranked evidence
also change planning performance.
In low-scoring scenes, the intervention
on risk-related evidence ranked 6--32
produces an average improvement of
1.8 PDMS points.

These observations reveal that the planning
response is influenced by evidence beyond
the highest attention ranks.
They further illustrate the relevance of
analyzing evidence through its effect on
planning outcomes rather than through
attention weights alone.

\subsection{Evidence Learning Dynamics}
\label{app:evidence_learning}

\paragraph{Experimental Protocol.}
To investigate evidence learning under different
attention normalization schemes, we initialize the
softmax and Sigmoid-L1 planners with identical model
parameters and train them under matched configurations.
Evidence groups are determined by attention rankings
from the initial softmax planner and remain fixed
throughout the analysis.
We extract value representations from the final
decoder layer and evaluate their trajectory
decodability using linear probes, without introducing
second-order aggregation.
The probes are fitted on 2,308 scenes and evaluated
on a separate set of 2,048 NavTest scenes.
We report the average displacement error (ADE)
at epochs 0, 7, and 15.

\begin{table}[!t]
    \centering
    \caption{Linear trajectory probing across attention
    ranks at different training stages.
    All ADE values are measured in meters.}
    \label{tab:evidence_learning_dynamics}
    \small
    \setlength{\tabcolsep}{8pt}
    \begin{tabular*}{\linewidth}{
        @{\extracolsep{\fill}}lcccccc@{}}
        \toprule
        & \multicolumn{3}{c}{Softmax}
        & \multicolumn{3}{c}{Sigmoid-L1} \\
        \cmidrule(lr){2-4}
        \cmidrule(lr){5-7}
        Attention Rank
        & Epoch 0 & Epoch 7 & Epoch 15
        & Epoch 0 & Epoch 7 & Epoch 15 \\
        \midrule
        1--5
        & 0.799 & 0.830 & 0.839
        & 1.368 & 0.809 & \textbf{0.816} \\
        6--32
        & 0.808 & 0.853 & 0.858
        & 1.330 & 0.828 & \textbf{0.829} \\
        33--129
        & 0.803 & 0.844 & 0.851
        & 1.366 & 0.812 & \textbf{0.808} \\
        \bottomrule
    \end{tabular*}
\end{table}

\paragraph{Learning Dynamics.}
As shown in Table~\ref{tab:evidence_learning_dynamics},
switching the normalization initially alters the value
representations, resulting in higher probe errors.
Through subsequent training, Sigmoid-L1 achieves lower
trajectory decoding errors across all evidence groups.
After 15 epochs, the relative ADE reductions over
softmax are 2.7\%, 3.4\%, and 5.1\% for the high-,
middle-, and low-ranked groups, respectively.

The increasing relative gains toward lower-ranked
evidence indicate that relaxing attention competition
particularly benefits the task-related decodability
of non-dominant evidence.
This observation complements our theoretical analysis
of asymmetric learning benefits and the intervention
results demonstrating the decision relevance of
non-dominant evidence.

\subsection{Detailed Scene-Level Analysis}
\label{app:scene_level_analysis}

\paragraph{Distribution of planning improvements.}
To characterize the effect of multi-evidence
normalization, we compare the original
softmax planner with its Sigmoid-L1 counterpart
over all 12,146 NavTest scenes.

Let $P_n^S$ and $P_n^G$ denote the planning
scores of the softmax and normalized sigmoid
planners on scene $n$, respectively.
The paired score difference is
\begin{equation}
    \Delta P_n=P_n^G-P_n^S.
\end{equation}
The overall planning improvement is
\begin{equation}
    \Delta P
    =
    \frac{1}{M}
    \sum_{n=1}^{M}\Delta P_n,
\end{equation}
where $M=12{,}146$.

We partition the evaluation scenes according
to the planning scores of the original
softmax baseline:
\begin{equation}
\begin{aligned}
    \mathcal{G}_0
    &=\{n:P_n^S=0\},\\
    \mathcal{G}_1
    &=\{n:0<P_n^S<70\},\\
    \mathcal{G}_2
    &=\{n:70\leq P_n^S<90\},\\
    \mathcal{G}_3
    &=\{n:P_n^S\geq90\}.
\end{aligned}
\end{equation}

For each group $\mathcal{G}_k$, we compute
the mean paired score change
\begin{equation}
    \Delta P_k
    =
    \frac{1}{|\mathcal{G}_k|}
    \sum_{n\in\mathcal{G}_k}\Delta P_n.
\end{equation}
Its contribution to the overall planning
improvement is defined as
\begin{equation}
    C_k
    =
    \frac{|\mathcal{G}_k|}{M}\Delta P_k.
\end{equation}
Since the groups partition the evaluation set,
\begin{equation}
    \Delta P
    =
    \sum_{k=0}^{3}C_k.
\label{eq:app_scene_contribution}
\end{equation}
This decomposition quantifies how different
scene groups contribute to the aggregate
planning improvement.

\begin{table}[!htb]
    \centering
    \caption{
    Scene-dependent planning improvements under
    multi-evidence normalization on NavTest.
    Contribution denotes the weighted contribution
    of each scene group to the overall PDMS change;
    contributions are computed from unrounded scene scores.
    }
    \label{tab:app_scene_level}
    \small
    \setlength{\tabcolsep}{6pt}

    \begin{tabular}{lrrrr}
        \toprule

        Baseline PDMS
        & Scenes
        & Fraction (\%)
        & $\Delta$PDMS
        & Contribution \\

        \midrule

        $0$
        & 520
        & 4.3
        & $+43.0$
        & $+1.8$ \\

        $(0,70)$
        & 351
        & 2.9
        & $+9.4$
        & $+0.3$ \\

        $[70,90)$
        & 2,503
        & 20.6
        & $-1.0$
        & $-0.2$ \\

        $[90,100]$
        & 8,772
        & 72.2
        & $-1.2$
        & $-0.9$ \\

        \midrule

        Overall
        & 12,146
        & 100.0
        & $+1.0$
        & $+1.0$ \\

        \bottomrule
    \end{tabular}
\end{table}

As shown in Table~\ref{tab:app_scene_level},
zero-score and low-scoring scenes account
for only 7.2\% of the evaluation set but
contribute approximately 2.1 points to the
overall PDMS improvement.

The performance reduction across the remaining
scene groups contributes approximately
$-1.1$ points.
Consequently, the concentrated improvements
in difficult scenes outweigh the performance
cost across the higher-scoring groups.

Because the groups are defined using baseline
scores, their available improvement ranges
are asymmetric.
The score-conditioned analysis is therefore
complemented by the bidirectional failure
transition analysis below.

\paragraph{Bidirectional zero-score transitions.}
Define the zero-score scene sets of the
softmax and normalized sigmoid planners as
\begin{equation}
\begin{aligned}
    \mathcal{Z}_S
    &=\{n:P_n^S=0\},\\
    \mathcal{Z}_G
    &=\{n:P_n^G=0\}.
\end{aligned}
\end{equation}

The recovered and newly introduced zero-score
scene sets are given by
\begin{equation}
\begin{aligned}
    \mathcal{Z}_{\mathrm{rec}}
    &=
    \mathcal{Z}_S\setminus\mathcal{Z}_G,\\
    \mathcal{Z}_{\mathrm{new}}
    &=
    \mathcal{Z}_G\setminus\mathcal{Z}_S.
\end{aligned}
\end{equation}
Persistent zero-score scenes correspond to
\begin{equation}
    \mathcal{Z}_{\mathrm{persistent}}
    =
    \mathcal{Z}_S\cap\mathcal{Z}_G.
\end{equation}

The net reduction in zero-score scenes is
therefore
\begin{equation}
\begin{aligned}
    |\mathcal{Z}_S|-|\mathcal{Z}_G|
    =
    |\mathcal{Z}_{\mathrm{rec}}|
    -
    |\mathcal{Z}_{\mathrm{new}}|.
\end{aligned}
\end{equation}

The complete scene transition matrix is
reported in
Table~\ref{tab:app_zero_transition}.

\begin{table}[!htb]
    \centering
    \caption{
    Bidirectional zero-score transitions between
    the softmax baseline and the Sigmoid-L1 planner.
    }
    \label{tab:app_zero_transition}
    \small
    \setlength{\tabcolsep}{8pt}

    \begin{tabular}{lrrr}
        \toprule

        & \multicolumn{2}{c}{Sigmoid-L1}
        & \\

        \cmidrule(lr){2-3}

        Baseline
        & Zero
        & Nonzero
        & Total \\

        \midrule

        Zero
        & 277
        & 243
        & 520 \\

        Nonzero
        & 117
        & 11,509
        & 11,626 \\

        \midrule

        Total
        & 394
        & 11,752
        & 12,146 \\

        \bottomrule
    \end{tabular}
\end{table}

Multi-evidence normalization recovers
243 original zero-score scenes and introduces
117 new zero-score scenes, resulting in a
net reduction of 126.

The relative reduction in the number of
zero-score scenes is
\begin{equation}
    R_{\mathrm{zero}}
    =
    \frac{520-394}{520}
    \times100\%
    =
    24.2\%.
\end{equation}
The recovery rate among the original
zero-score scenes is
\begin{equation}
    R_{\mathrm{rec}}
    =
    \frac{243}{520}
    \times100\%
    =
    46.7\%.
\end{equation}

The recovery of previously failed scenes
exceeds the emergence of new zero-score
scenes.
This net improvement is consistent with
the threshold structure of safety-constrained
planning discussed in
Section~\ref{sec:attention_learning}.

\subsection{Internal Attention Analysis}
\label{app:internal_attention_analysis}

We further investigate how different internal
attention components influence trajectory
planning.
These supplementary experiments are conducted
on the trained Sigmoid-L1 planner.

\paragraph{Cross-scene representation intervention.}
Consider a recipient driving scene $X_r$
and a donor scene $X_d$.
For a given attention layer, let
\begin{equation}
    (Q_r,K_r,V_r)
\end{equation}
and
\begin{equation}
    (Q_d,K_d,V_d)
\end{equation}
denote their corresponding query, key,
and value representations.

Let $\mathcal{A}(Q,K,V)$ denote the
attention computation using the original
normalization of the evaluated planner.
The native recipient aggregation is
\begin{equation}
    H_r
    =
    \mathcal{A}(Q_r,K_r,V_r).
\end{equation}
To investigate individual attention components,
we construct the following interventions:
\begin{align}
    H_r^{Q}
    &=
    \mathcal{A}(Q_d,K_r,V_r),\\
    H_r^{K}
    &=
    \mathcal{A}(Q_r,K_d,V_r),\\
    H_r^{V}
    &=
    \mathcal{A}(Q_r,K_r,V_d).
\end{align}

We additionally consider direct replacement
of the attention weights.
Writing the recipient and donor weight
matrices as $A_r$ and $A_d$, respectively,
the corresponding intervention is
\begin{equation}
    H_r^{A}
    =
    A_dV_r.
\end{equation}
Each intervened representation is propagated
through the remaining planning network.

These interventions characterize the influence
of individual internal representations under
the selected cross-scene replacement protocol.

\paragraph{Effect of query, key, and value representations.}
Table~\ref{tab:app_qkv_intervention}
reports the cross-scene intervention results
on a turning-related cohort containing
384 scene pairs.

\begin{table}[!htb]
    \centering
    \caption{
    Cross-scene interventions on different
    attention components in the planning decoder.
    L2 and L3 denote the second and third
    decoder layers, respectively.
    }
    \label{tab:app_qkv_intervention}
    \small
    \setlength{\tabcolsep}{6pt}

    \begin{tabular}{llrrr}
        \toprule

        Layer
        & Intervention
        & $\Delta$PDMS
        & New zero
        & Recovered zero \\

        \midrule

        L2
        & Query
        & $-0.0$
        & 0
        & 0 \\

        L2
        & Key
        & $-1.1$
        & 5
        & 1 \\

        L2
        & Value
        & $-4.5$
        & 17
        & 4 \\

        L2
        & Attention weights
        & $-1.2$
        & 5
        & 1 \\

        \midrule

        L3
        & Query
        & $-4.2$
        & 23
        & 5 \\

        L3
        & Key
        & $-3.0$
        & 14
        & 2 \\

        L3
        & Value
        & $-51.5$
        & 203
        & 0 \\

        L3
        & Attention weights
        & $-5.8$
        & 26
        & 1 \\

        \bottomrule
    \end{tabular}
\end{table}

Among the evaluated interventions,
cross-scene replacement of the final-layer
value representations produces the largest
planning degradation.
The same intervention also introduces
substantially more zero-score scenes than
replacement of queries, keys, or attention
weights.

These results highlight the importance of
value representations for trajectory planning.
They also show that the planning response
to internal representation replacement
depends strongly on the intervened decoder
layer.

The results characterize sensitivity to
cross-scene replacement rather than
isolated contributions of individual
components under the native input.

\paragraph{Sensitivity across scene-pair conditions.}
We additionally compare the effects of
value replacement under different scene-pair
conditions, including turning-related,
travel-distance-related, and same-strategy
control pairs.

\begin{table}[!htb]
    \centering
    \caption{
    Effects of value replacement across
    scene-pair conditions.
    Each condition contains 384 scene pairs.
    }
    \label{tab:app_value_replacement}
    \small
    \setlength{\tabcolsep}{6pt}

    \begin{tabular}{lrrrr}
        \toprule

        Scene-pair condition
        & Native PDMS
        & L2 $\Delta$PDMS
        & L3 $\Delta$PDMS
        & L3 new zero \\

        \midrule

        Turning
        & 89.9
        & $-4.5$
        & $-51.5$
        & 203 \\

        Travel distance
        & 91.4
        & $-1.9$
        & $-29.6$
        & 106 \\

        Same strategy
        & 91.4
        & $-0.5$
        & $-16.6$
        & 67 \\

        \bottomrule
    \end{tabular}
\end{table}

Across the three scene-pair conditions,
value replacement in the third decoder
layer produces a larger performance change
than replacement in the second layer.
This observation suggests that the later
attention computation contains information
closely related to the resulting driving
trajectory under the intervention protocol.

Taken together, these supplementary
intervention results motivate analyzing
attention through both the distribution
of evidence weights and the information
encoded by their value representations.

\subsection{Computational Complexity}
\label{app:computational_complexity}

\paragraph{Multi-evidence normalization.}
Let $N_q$ and $N_k$ denote the numbers of
query and key tokens, respectively,
and let $d_h$ denote the dimension of
each attention head.

The attention-logit computation has
complexity
\begin{equation}
    O(N_qN_kd_h).
\end{equation}
Both softmax and normalized sigmoid
perform elementwise transformations and
normalization over the key-token dimension.
Their normalization complexity is
\begin{equation}
    O(N_qN_k).
\end{equation}

The first-order value aggregation has
complexity
\begin{equation}
    O(N_qN_kd_h).
\end{equation}
Therefore, replacing softmax with normalized
sigmoid retains the asymptotic computational
complexity of standard attention.

The normalization replacement itself
introduces no additional learnable
parameters.

\paragraph{Second-order aggregation.}
For a single query and a value representation
of dimension $d$, explicitly computing the
full weighted covariance
\begin{equation}
    \Sigma
    =
    \sum_{i=1}^{N_k}
    a_i(v_i-\mu)(v_i-\mu)^\top
\end{equation}
requires
\begin{equation}
    O(N_kd^2)
\end{equation}
operations using a direct dense formulation.

The resulting covariance representation
contains $d^2$ entries, of which
\begin{equation}
    \frac{d(d+1)}{2}
\end{equation}
are distinct due to covariance symmetry.

For $N_q$ queries, the direct dense
covariance computation has complexity
\begin{equation}
    O(N_qN_kd^2).
\end{equation}
The additional projection cost depends on
the implementation of the covariance
mapping $\mathcal{P}$.

Our final configuration introduces covariance
aggregation into a single attention layer,
rather than applying full second-order
aggregation throughout the entire planning
Transformer.

\subsection{Effect of Further Relaxing Attention Competition}
\label{app:competition_strength}

To further investigate the effect of attention competition
on driving decisions, we introduce a power exponent $L$
into the normalized sigmoid formulation:
\begin{equation}
    a_i(L)
    =
    \frac{\sigma(z_i)^L}
    {\sum_{j=1}^{N}\sigma(z_j)^L},
    \qquad L>0.
\end{equation}
When $L=1$, this formulation recovers our multi-evidence
normalization. For any two evidence representations,
their logarithmic weight ratio satisfies
\begin{equation}
    \log\frac{a_i(L)}{a_j(L)}
    =
    L\log\frac{\sigma(z_i)}{\sigma(z_j)}.
\end{equation}
Reducing $L$ therefore further moderates the relative
competition between evidence representations.
In the limiting case,
\begin{equation}
    \lim_{L\to0^+}a_i(L)=\frac{1}{N},
\end{equation}
which corresponds to uniform evidence aggregation.

\begin{table}[!t]
    \centering
    \caption{
    Effect of further relaxing attention competition
    through different power exponents. PDMS values are
    rounded to one decimal; $\Delta$PDMS is computed
    from unrounded scores relative to $L=1.00$.
    }
    \label{tab:competition_strength}
    \small
    \setlength{\tabcolsep}{8pt}
    \begin{tabular*}{\linewidth}{
        @{\extracolsep{\fill}}lcc@{}}
        \toprule
        Exponent $L$
        & PDMS $\uparrow$
        & $\Delta$PDMS \\
        \midrule
        0.25 & 89.5 & $-0.7$ \\
        0.50 & 90.2 & $-0.1$ \\
        0.75 & 90.1 & $-0.1$ \\
        1.00 (Ours) & \textbf{90.3} & $0.0$ \\
        \bottomrule
    \end{tabular*}
\end{table}

As shown in Table~\ref{tab:competition_strength},
the original normalized sigmoid formulation achieves
the highest PDMS among the evaluated configurations.
Further relaxing attention competition does not yield
additional planning benefits, with a more pronounced
performance degradation at $L=0.25$.

These results suggest that effective multi-evidence
aggregation requires a balance between preserving
the contributions of dominant evidence and utilizing
non-dominant evidence, rather than simply pursuing
a more uniform attention distribution.
% =========================================================
% D. Qualitative Results
% =========================================================

\section{Qualitative Results}
\label{app:qualitative_results}

\begin{figure*}[!t]
    \centering
    \includegraphics[width=\textwidth]{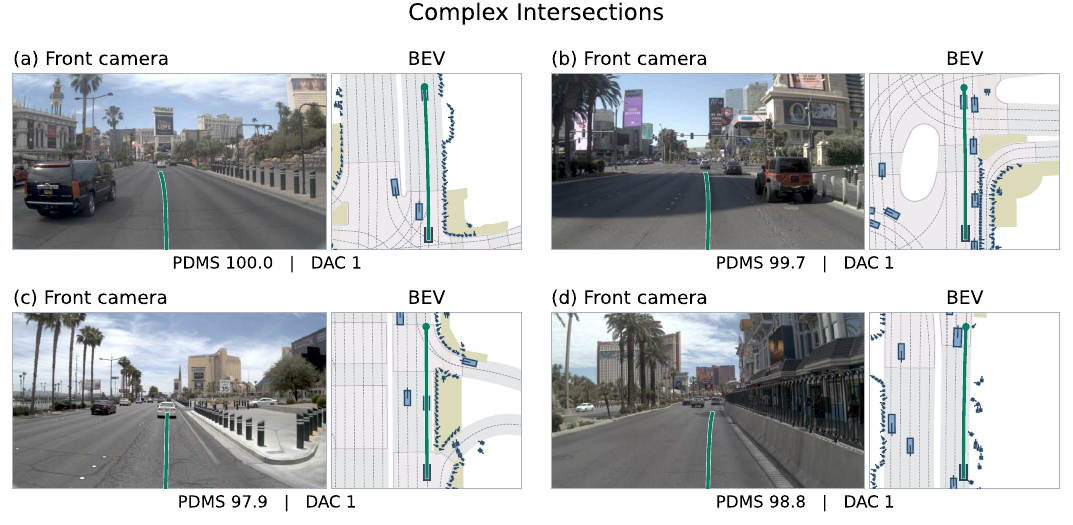}
    \caption{
    Representative qualitative planning results
    of Multi-Evidence Attention.
    }
    \label{fig:app_fig1}
\end{figure*}

\begin{figure*}[!t]
    \centering
    \includegraphics[width=\textwidth]{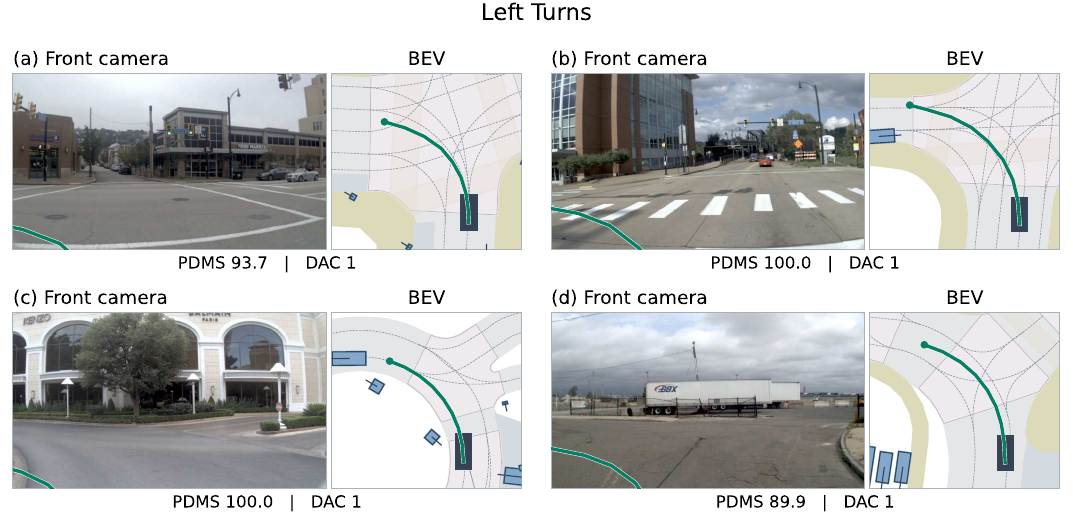}
    \caption{
    Additional qualitative planning results
    across diverse driving scenarios.
    }
    \label{fig:app_fig2}
\end{figure*}

\begin{figure*}[!t]
    \centering
    \includegraphics[width=\textwidth]{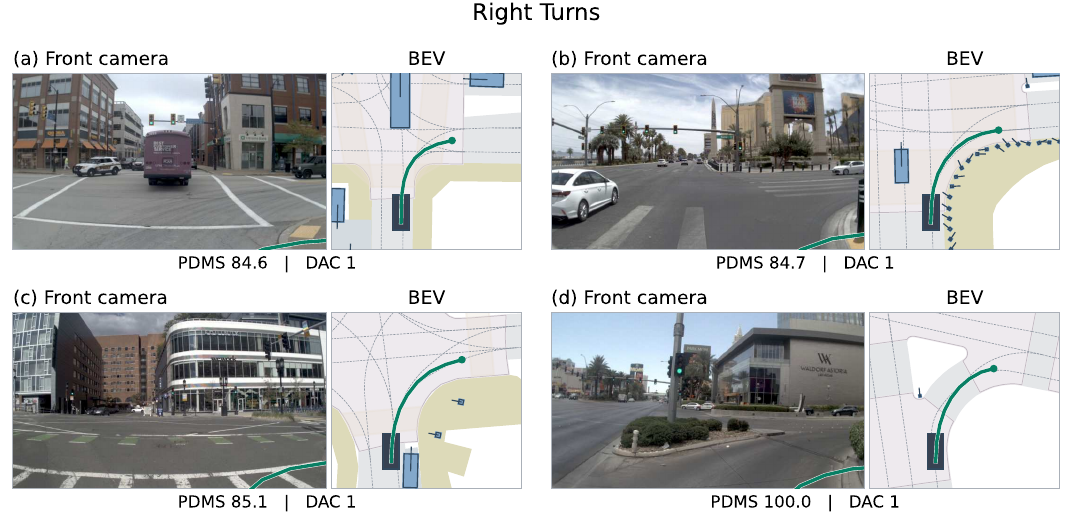}
    \caption{
    Further qualitative visualizations of
    predicted driving trajectories.
    }
    \label{fig:app_fig3}
\end{figure*}

\paragraph{Planning Visualization.}
Figures~\ref{fig:app_fig1}--\ref{fig:app_fig3}
present representative qualitative planning results
across diverse driving scenarios.
The visualizations include front-view observations,
predicted ego trajectories, surrounding traffic
participants, and road geometry, together with
the corresponding planning scores.
These results illustrate the planning behavior
of Multi-Evidence Attention under different
traffic conditions.

\begin{figure*}[!t]
    \centering
    \includegraphics[width=\textwidth]{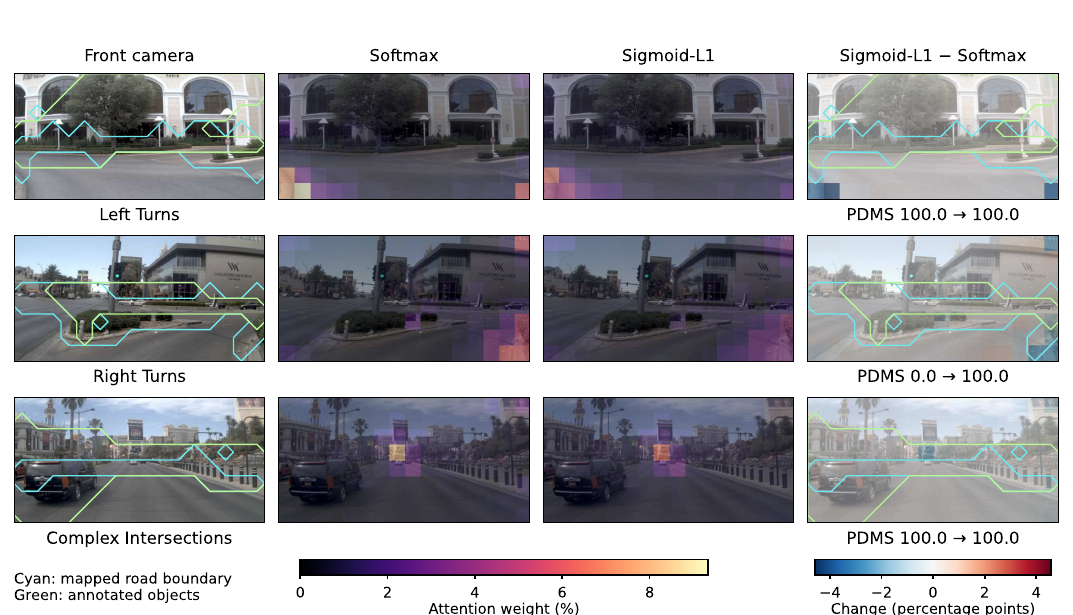}
    \caption{
    Visualization of attention distributions under
    softmax and Sigmoid-L1 normalization.
    The difference maps illustrate spatial changes
    in attention weights, with road boundaries and
    annotated traffic objects providing spatial context.
    The corresponding PDMS values are reported
    for each scene.
    }
    \label{fig:app_attention}
\end{figure*}

\paragraph{Attention Visualization.}
Figure~\ref{fig:app_attention} compares the attention
distributions of softmax and Sigmoid-L1 across
representative driving scenarios.
The attention difference maps reveal how normalized
sigmoid redistributes evidence weights across
spatial regions.
Rather than concentrating predominantly on a limited
set of highly responsive tokens, Sigmoid-L1 adjusts
the relative contributions of multiple traffic
evidence representations.
The corresponding planning outcomes provide
a qualitative illustration of the relationship
between attention redistribution and driving
decisions, complementing the theoretical and
quantitative analyses in the main paper.

\clearpage

% TODO:
% If measured results are available, add a table
% reporting parameter count, FLOPs, inference
% latency, hardware, numerical precision,
% and inference batch size for:
%
% 1. Baseline
% 2. Sigmoid-L1
% 3. Full MEA

\end{document}